\documentclass[10pt,twocolumn,letterpaper]{article}
\usepackage[pagenumbers]{cvpr}

\usepackage{iftex}
\ifPDFTeX
\fi

\makeatletter
\renewcommand\paragraph{\@startsection{paragraph}{4}{\z@}{\baselineskip}{-1em}{\normalfont\normalsize\bfseries}}
\makeatother
\usepackage[T1]{fontenc} 
\usepackage{currfile}
\usepackage{caption}
\usepackage{multirow}
\usepackage{colortbl}

\newcommand{\method}{LookSeg\xspace}
\newcommand{\dvopd}{DV-OPD\xspace}

\newcommand{\cmark}{\checkmark}

\newcommand{\best}[1]{\textbf{#1}}
\newcommand{\second}[1]{\underline{#1}}
\definecolor{oursrow}{RGB}{232,242,250}

\newcommand{\lopd}{\mathcal{L}_{\mathrm{OPD}}}
\newcommand{\lsp}{\mathcal{L}_{\mathrm{sp}}}
\newcommand{\lproto}{\mathcal{L}_{\mathrm{proto}}}
\newcommand{\LN}{\mathrm{LN}}
\newcommand{\KL}{\mathrm{KL}}
\newcommand{\JSD}{\mathrm{JSD}}
\DeclareMathOperator*{\softmax}{softmax}
\DeclareMathOperator{\sg}{sg}

\usepackage{algorithm}     
\usepackage{algpseudocode}
\newcommand{\suppneedspace}[1]{%
  \par\begingroup
  \dimen0=\dimexpr\pagegoal-\pagetotal\relax
  \ifdim\dimen0<#1\relax\newpage\fi
  \endgroup
}

\usepackage{tcolorbox}
\definecolor{promptstu}{RGB}{55,108,215}
\definecolor{promptteach}{RGB}{204,113,20}
\definecolor{prompttag}{RGB}{76,157,246}
\newcommand{\pph}[1]{\textcolor{red}{\textbf{#1}}}
\newcommand{\ptag}[1]{\textcolor{prompttag}{\texttt{#1}}}
\newtcolorbox{promptbox}[2]{%
  colback=black!3,colframe=#1,colbacktitle=#1,coltitle=white,
  title={#2},fonttitle=\sffamily\bfseries\normalsize,
  fontupper=\small,arc=7pt,boxrule=0.5pt,
  left=8pt,right=8pt,top=5pt,bottom=7pt,
  toptitle=4pt,bottomtitle=4pt,
  equal height group=promptpair
}

\definecolor{cvprblue}{rgb}{0.21,0.49,0.74}
\usepackage[breaklinks,colorlinks,allcolors=cvprblue]{hyperref}

\title{Look Where You Reason: Reasoning-Guided Spatial Grounding\\for Distilling Reasoning Segmentation Models}

\author{%
Wanjun Du\textsuperscript{1,{\scriptsize$\star$}},
Zifeng Yuan\textsuperscript{2,{\scriptsize$\star$}},
Tingting Chen\textsuperscript{2,{\scriptsize$\star$}},
Yuhao Su\textsuperscript{1},
Fucai Ke\textsuperscript{3}\\
Xianda Guo\textsuperscript{4,\textdagger},
Qian Zhou\textsuperscript{4},
Jiang Xin\textsuperscript{1},
Beibei Lin\textsuperscript{2},
Shunli Zhang\textsuperscript{1,\textdaggerdbl}\\[0.5em]
\textsuperscript{1}Beijing Jiaotong University\quad 
\textsuperscript{2}National University of Singapore\\
\textsuperscript{3}Monash University\quad
\textsuperscript{4}Wuhan University
}

\renewcommand{\footnoterule}{%
  \kern-3pt
  \hrule width 0.25\columnwidth
  \kern 2.6pt
}

\begin{document}
\ifXeTeX\fi
\twocolumn[{
\renewcommand\twocolumn[1][]{#1}%
\maketitle
\begin{center}
\captionsetup{type=figure}
\includegraphics[width=\textwidth]{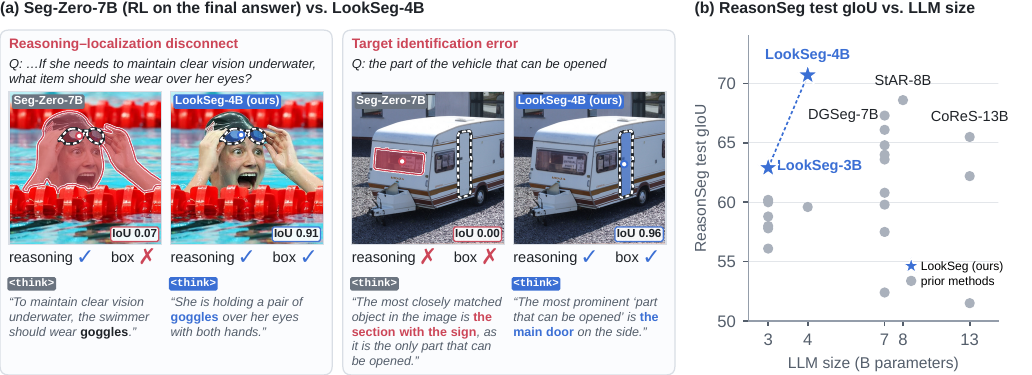}
\caption{\textbf{Looking where it reasons.}
(a) Red headings describe error types in reasoning segmentation: correct target identification with an incorrect box (first example), and incorrect target identification (second).
\method-4B correctly identifies and localizes both targets.
Quotes are verbatim reasoning excerpts; bold marks target mentions (Seg-Zero: black if correct, red if incorrect; \method: blue).
Dashed outlines indicate ground truth.
(b) On ReasonSeg test, \method-4B exceeds StAR-8B by 2.1 gIoU points with half as many LLM parameters.}
\label{fig:teaser}
\end{center}

}]

\makeatletter
\begingroup
\renewcommand{\thefootnote}{}
\renewcommand{\@makefntext}[1]{\noindent #1}
\footnotetext{%
  \begin{tabular}[t]{@{}l@{\hspace{0.25em}}l@{}}
  \raisebox{0.3ex}{\scriptsize\textdaggerdbl} & Corresponding Author\\
  \raisebox{0.3ex}{\scriptsize\textdagger} & Project Leader\\
  {\scriptsize$\star$} & Equal Contribution
  \end{tabular}%
}
\endgroup
\makeatother

\begin{abstract}
Reasoning segmentation requires multimodal large language models (MLLMs) to identify and segment target regions through visual reasoning. However, existing methods face two key challenges: (1) inaccurate reasoning and (2) a mismatch between reasoning and spatial grounding, where correct reasoning does not always lead to correct localization.
To address these challenges, we propose \textbf{Look Where You Reason}, a framework consisting of Dual-View On-Policy Distillation (DV-OPD) and Reasoning-Guided Spatial Grounding (RSG).
First, DV-OPD calibrates \textbf{what} the student reasons.
Its teacher combines target-crop evidence with the full image and provides token-level supervision for reasoning and answers along student-generated trajectories.
This strengthens the student's ability to reason about targets from the full image alone.
Second, RSG directs \textbf{where} the student looks.
By supervising reasoning-guided spatial routing, RSG explicitly links reasoning representations to specific image regions.
The resulting grounding memory guides box prediction and allows localization learning to indirectly supervise reasoning representations.
Both components are used only during training, introducing no additional inference cost. Experiments show that our 3B model outperforms all methods using the same backbone. Our 4B model achieves 70.7\% gIoU and 65.9\% cIoU on the ReasonSeg test set, outperforming even 7B\textendash{}13B models. These improvements generalize across model families and scales.
\end{abstract}

\section{Introduction}
\label{sec:intro}

Reasoning segmentation~\cite{lai2024lisa} asks a model to segment the object implied by a query, which names no category and can be resolved only by reasoning about the scene.
Recent multimodal large language models (MLLMs) address it by reasoning about the query in text and then writing a box and a point that a promptable segmenter~\cite{kirillov2023sam,ravi2025sam2} turns into a mask~\cite{liu2025segzero,liu2025visionreasoner}.

Most of these methods are trained with reinforcement learning on verifiable rewards~\cite{shao2024deepseekmath,guo2025deepseekr1}, which score each response by the format and IoU of its final answer~\cite{liu2025segzero,ke2025explain,liu2025visionreasoner,wang2025pixelthink,he2026dr2seg,yang2026dpad}.
The reasoning itself receives no direct supervision: nothing checks what it infers or where in the image it looks.
Errors therefore arise in two ways (\cref{fig:teaser}a): the reasoning may infer the wrong target, or it may name the correct target while the predicted box covers only part of it or lands elsewhere, a \emph{reasoning--localization disconnect}.
Our oracle analysis shows that the box is the main bottleneck: replacing the predicted box of an RL-trained model with the ground truth raises its gIoU by 16.4, compared with only 4.8 for the point (\cref{tab:oracle}).

We argue that the reasoning should be supervised directly in both what it infers and where it looks.
We therefore propose Look Where You Reason (\method), which supervises the reasoning in these two complementary ways during training and keeps only the student at inference.

First, we propose Dual-View On-Policy Distillation (\dvopd) supervises what the student infers.
On-policy distillation~\cite{agarwal2024gkd,gu2024minillm} lets the student sample its own responses while a teacher scores every token, giving dense feedback on the reasoning at the states the student actually visits.
A teacher that sees only the same image, however, adds little localization knowledge, so we give it privileged information~\cite{vapnik2009lupi,lopezpaz2016unifying} during training (\cref{fig:analysis}c).
Unlike the box as text, which lets the teacher copy coordinates, or a crop alone as in Vision-OPD~\cite{yuan2026visionopd}, our dual-view teacher keeps the full-image frame and sees the crop without its location, so the crop guides where to look rather than what to answer (\cref{sec:dvopd}).

Second, we design Reasoning-Guided Spatial Grounding (RSG) supervises where the student looks.
Token-level distillation supervises outputs but does not explicitly align reasoning representations with target regions.
RSG pools the student's reasoning states into a query, routes it over the image tokens, and supervises the resulting spatial distribution with the target region, so the reasoning states are trained to indicate where the target lies.
The routed evidence and its position form a grounding memory that is gated into the hidden states predicting the box.
RSG is used only during training and adds no inference cost.

Trained without ReasonSeg data, our 3B model outperforms all methods with the same Qwen2.5-VL-3B backbone on all four metrics.
Our 4B model improves its base model by 40.4 test gIoU and reaches 70.7 gIoU and 65.9 cIoU on ReasonSeg test, surpassing even 7B--13B models (\cref{fig:teaser}b).
The gains further generalize across model families and scales and transfer to referring segmentation.

Our main contributions are as follows:
\begin{itemize}[leftmargin=*,itemsep=2pt,topsep=2pt]

\item We propose a reasoning segmentation framework with Dual-View On-Policy Distillation (DV-OPD), whose teacher supervises tokens along student-generated trajectories using target evidence, enhancing student reasoning.
\item We identify a \emph{reasoning--localization disconnect} and introduce RSG to explicitly link reasoning representations, target regions, and localization learning through spatial supervision, without inference overhead.
\item Our 3B model leads among methods sharing the same backbone, while our 4B model outperforms all compared methods, including larger 7B--13B models. These gains generalize across teacher--student pairs and extend to referring segmentation.
\end{itemize}

\section{Related Work}
\label{sec:related}

\begin{figure*}[t]
    \centering
    \includegraphics[width=1\textwidth]{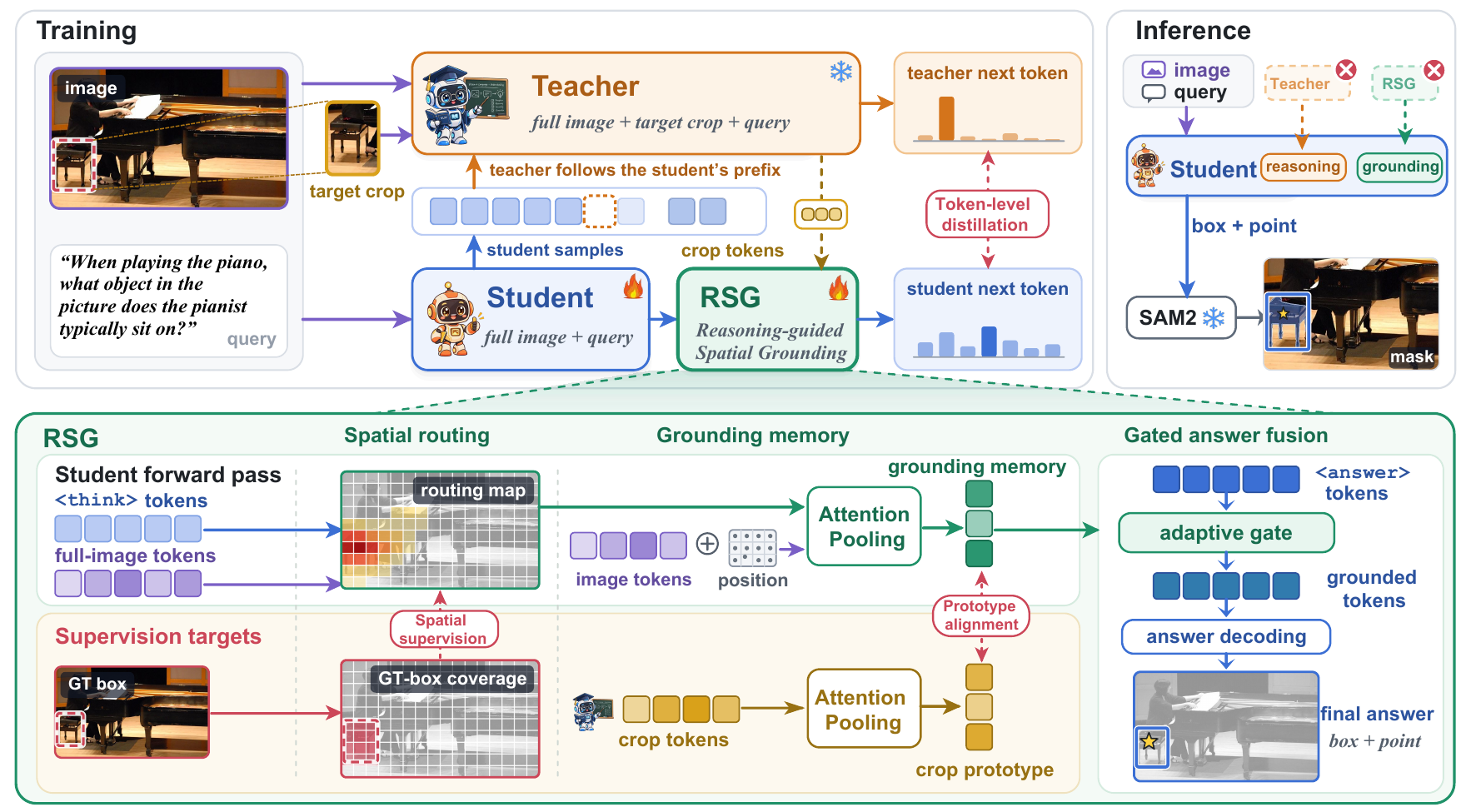}
    \caption{\textbf{Overview of \method.}
    \textbf{Training:} a frozen teacher that also sees a target crop distills the student on its own samples (token-level distillation).
    \textbf{RSG:} the pooled reasoning state routes over image tokens under spatial supervision; the routed tokens form a grounding memory, gated into the answer states and aligned with the teacher's crop prototype.
    \textbf{Inference:} only the student and frozen SAM2 remain.}
    \label{fig:overview}
\end{figure*}

\paragraph{Reasoning segmentation.}
LISA~\cite{lai2024lisa} introduced reasoning segmentation and the ReasonSeg benchmark, studying segmentation of targets specified by implicit queries.
Related MLLM-based methods include GSVA~\cite{xia2024gsva}, which handles multiple or absent targets, and GLaMM~\cite{rasheed2024glamm}, which links generated text to segmentation masks. Seg-Zero~\cite{liu2025segzero} and VisionReasoner~\cite{liu2025visionreasoner} generate reasoning and spatial prompts for a frozen segmenter, training the MLLM with GRPO~\cite{shao2024deepseekmath} using format and IoU rewards.
Later methods shorten or restructure reasoning~\cite{wang2025pixelthink,he2026dr2seg} and reward discriminative target descriptions~\cite{yang2026dpad}.
Others decouple semantic and geometric prompts~\cite{zhao2026segdep}, gate semantic and spatial predictions~\cite{zeng2026dgseg}, or tune selected rollouts~\cite{yun2026star}.
RSVP~\cite{lu2025rsvp} uses visual marks to prompt a proprietary MLLM.
Across these approaches, translating target reasoning into accurate spatial localization remains a shared challenge~\cite{du2026weatherreasonseg}.
 CoPRS~\cite{lu2026coprs} derives a positional-prior heatmap from reasoning, supervises it with ground-truth masks, and decodes the mask from it.
SegCompass~\cite{lu2026segcompass} also passes a reasoning-derived heatmap to a mask decoder.
RSG routes visual evidence using pooled reasoning states under box supervision and feeds it into token-level answer distillation, allowing localization learning to supervise reasoning representations.
RSG is removed at deployment, adding no inference overhead.

\paragraph{On-policy distillation.}
Teacher--student learning has been widely explored
in computer vision, including approaches that
dynamically update teachers during student
training~\cite{chen2024dual}. On-policy distillation (OPD) extends knowledge distillation~\cite{hinton2015distilling} by matching teacher distributions on student-generated sequences~\cite{agarwal2024gkd,gu2024minillm,yang2025qwen3}.
This reduces training--generation mismatch, following the imitation-learning principle of supervising learners on states induced by their own policies~\cite{ross2011dagger}.
DistiLLM~\cite{ko2024distillm} improves distillation efficiency through skew-KL objectives and adaptive off-policy training.
Speculative knowledge distillation~\cite{xu2025speculative} selectively replaces student-proposed tokens with teacher samples to improve training trajectories.
For MLLMs, Vision-OPD~\cite{yuan2026visionopd} distills a crop-conditioned teacher into a full-image student on student-generated responses using a token-level divergence.
OPD-V~\cite{aniri2026opdv} incorporates teachers conditioned on zoomed and masked images; both methods target visual question answering.
Extending OPD to reasoning segmentation requires privileged teacher inputs that support target identification and preserve the full-image coordinate reference for precise localization.
We therefore investigate a dual-view teacher that combines the full image and a target crop without directly revealing the answer coordinates.

\section{Method}
\label{sec:method}

In this section, we introduce Look Where You Reason (\cref{fig:overview}).
It combines Dual-View On-Policy Distillation (DV-OPD;~\cref{sec:dvopd}) with Reasoning-Guided Spatial Grounding (RSG;~\cref{sec:spatial_thinking}).
A frozen teacher receives the full image and a target crop, supervising reasoning and localization along student-generated trajectories.
RSG explicitly links reasoning representations to target regions and fuses regional evidence into answer prediction.
The teacher and RSG are used only during training (\cref{sec:optimization}).

\subsection{Problem Formulation}
\label{sec:problem}

Reasoning segmentation aims to identify and segment target regions based on the implicit semantics of a natural language query.
Given an image $I$ and a query $q$, our approach first generates reasoning and spatial prompts, then performs segmentation.
The student $\pi_\theta$ receives $x_S=(I,q)$ and generates a response $y=(y^{\mathrm{think}},y^{\mathrm{ans}})$.
Here, $y^{\mathrm{think}}$ contains the reasoning, and $y^{\mathrm{ans}}$ contains the predicted bounding boxes and point prompts.
The two parts are enclosed by \texttt{<think>} and \texttt{<answer>} tags, respectively.
A frozen segmenter $S$ (SAM2~\cite{ravi2025sam2}) receives the original image and the predicted spatial prompts.
It generates one mask per target, and the union of these masks forms the final prediction $\hat M$.
Each training image--query pair is associated with a set of ground-truth target boxes $\mathcal B$.
These annotations define both the teacher crop and RSG's spatial supervision and are unavailable at inference.

\subsection{Dual-View On-Policy Distillation}
\label{sec:dvopd}

DV-OPD uses a target crop to give the teacher evidence while retaining the full image as the coordinate reference.
The teacher provides token-level supervision for reasoning and localization along student-generated trajectories.

\paragraph{Privileged teacher view.}
In reasoning segmentation, models must identify the target implied by the query and predict precise box and point coordinates in the full-image frame.
Conditioning the teacher on the full image alone preserves this coordinate reference but provides no additional visual cue highlighting the annotated target.
A target crop supplies focused evidence for target identification, but lacks the global reference needed to predict full-image coordinates.
Providing ground-truth boxes as text leaks the answer coordinates to the teacher, creating a copying shortcut that can bias distillation toward final-answer imitation.
We therefore combine the full image and target crop, giving the teacher explicit target evidence while retaining the scene context and coordinate reference required for localization.
The teacher receives $x_T=(I,C(I,\mathcal B),q)$ without the crop's full-image coordinates, while the student receives only $x_S=(I,q)$.
Among these teacher-input variants, the dual view yields the best distilled student (\cref{fig:analysis}c).

\paragraph{On-policy token-level supervision.}
To address inaccurate target reasoning, we use the dual-view teacher to provide dense token-level supervision for reasoning and localization.
We apply this supervision to student-generated trajectories, so teacher feedback is conditioned on the student's own generation history.
Teacher-generated traces may not adequately cover these contexts, motivating our on-policy formulation.

At each update, we sample a response $y$ from the old policy $\pi_{\theta_{\mathrm{old}}}(\cdot\mid x_S)$ and evaluate both models under the same prefix:
\begin{equation}
    p_t = \pi_\theta(\cdot\mid x_S,y_{<t}),\qquad
    q_t = \pi_T(\cdot\mid x_T,y_{<t}).
    \label{eq:prefix}
\end{equation}
The teacher supplies a full next-token distribution at each supervised position without generating a separate reference sequence.
We compare distillation on student- and teacher-generated trajectories in \cref{fig:analysis}d.

Because box and point predictions affect mask quality, we emphasize localization while retaining supervision of reasoning.
The answer span is typically shorter than the reasoning trace, so uniform token weighting can underemphasize localization.
We set $w_{\mathrm{think}}=1$ and $w_{\mathrm{ans}}=4$.
At each supervised position $t$, $w_t=w_{\mathrm{think}}$ for reasoning tokens and $w_t=w_{\mathrm{ans}}$ for answer tokens.
Excluded positions receive $w_t=0$.
We examine the choice of answer weight in the supplementary ablations.
The distillation loss is
\begin{equation}
    \mathcal L_{\mathrm{OPD}}
    =
    \frac{\sum_t w_t\operatorname{JSD}(p_t,q_t)}
         {\sum_t w_t},
    \label{eq:opd}
\end{equation}
where $\operatorname{JSD}$ measures divergence between the full-vocabulary distributions with equal mixture weights.
With RSG, $p_t$ at answer positions is replaced by the fused distribution $\bar p_t$ (\cref{sec:grounding_memory}).

\subsection{Reasoning-Guided Spatial Grounding}
\label{sec:spatial_thinking}

DV-OPD supervises output tokens without explicitly constraining the association between reasoning representations and target regions.
RSG uses reasoning to guide spatial routing, supervised by ground-truth target boxes during training.
The grounding memory allows answer-token distillation to indirectly supervise reasoning representations.

\paragraph{Reasoning-guided spatial routing.}
We keep the sampled response $y$ fixed and perform another differentiable student training forward pass. We mean-pool the final-layer hidden representations of the thinking segment to obtain a sample-level vector $r$. We also extract the final-layer representations at the full-image visual-token positions. Let $v_i$ denote the representation at the $i$-th position, and let $N$ be the number of visual tokens.

The spatial router applies layer normalization and separate learned linear projections to $r$ and each $v_i$. It then applies $\ell_2$ normalization to obtain the query $z_r$ and visual keys $k_i$. We compute the spatial distribution $A$ as
\begin{equation}
    a_i=
    \frac{\exp(z_r^\top k_i/\tau)}
         {\sum_{j=1}^{N}\exp(z_r^\top k_j/\tau)},
\label{eq:spatial_routing}
\end{equation}
where $\tau$ is a temperature parameter. The distribution $A$ assigns weights to full-image visual positions conditioned on the thinking representation.

The supervision target is the coverage distribution $G$, in which $G_i$ is proportional to the fraction of the grid cell of $v_i$ covered by the target boxes $\mathcal B$ (details in the supplementary material). We use the KL divergence between the target coverage distribution $G$ and the predicted distribution $A$ as the spatial loss:
\begin{equation}
    \mathcal L_{\mathrm{sp}}
    =\operatorname{KL}(G\|A).
\label{eq:spatial_loss}
\end{equation}
This loss backpropagates through the router to the student's thinking hidden representations and the visual representation branch. This explicitly constrains the association between thinking representations and the target region.

\paragraph{Grounding memory.}
\label{sec:grounding_memory}
To use the spatial association for localization-answer learning, we construct a grounding memory from the predicted distribution $A$. Prototype alignment and answer fusion then connect this regional information to localization learning.

We use the predicted spatial weights to aggregate full-image visual representations. We also retain spatial information about the attended regions through a geometry vector $s_i$ of each visual grid cell, which encodes its normalized position and size (details in the supplementary material). The grounding memory is
\begin{equation}
    m=\operatorname{LN}
    \left(
        \sum_{i=1}^{N}a_iW_vv_i+
        \operatorname{MLP}\!
        \left(\sum_{i=1}^{N}a_is_i\right)
    \right),
\label{eq:grounding_memory}
\end{equation}
where $W_v$ maps visual representations into the memory space, and  $\operatorname{LN}$ denotes layer normalization. The first term aggregates visual content. The second encodes geometry aggregated with the same spatial weights. Each sample produces one memory vector that summarizes the content and spatial location of the attended regions. Ground-truth box coordinates are not directly inserted into the memory.

To constrain the aggregated memory content, the teacher performs a forward pass on the same student response $y$. Its pooled thinking representation guides weighted pooling over the target-crop visual tokens to obtain $z_{\mathrm{crop}}$. We project the student memory and teacher crop representation into a common space and minimize their cosine distance:
\begin{equation}
    \mathcal L_{\mathrm{proto}}
    =
    1-\operatorname{cos}
    \left(
        P_Sm,\,
        \operatorname{sg}(P_Tz_{\mathrm{crop}})
    \right),
\label{eq:prototype_loss}
\end{equation}
where $\operatorname{cos}$ denotes cosine similarity. The student projection $P_S$ is learnable. The teacher projection $P_T$ remains fixed after initialization. The operator $\operatorname{sg}$ denotes stop-gradient. This loss encourages the student memory to approach the teacher's target-crop representation in the projected space.

\paragraph{Gated answer fusion.}
We fuse the grounding memory only at answer-prediction positions, including the answer tags. Let $h_t$ be the final-layer state, before the output head, used to predict $y_t$ given $x_S$ and $y_{<t}$. A learned gate $g_t\in[g_{\min},1]^d$, computed from $h_t$ and $m$ (details in the supplementary material), controls residual fusion:
\begin{equation}
    \widetilde h_t
    =h_t+\alpha\,g_t\odot W_om,
\label{eq:answer_fusion}
\end{equation}
where $\alpha$ controls the fusion strength, $\odot$ denotes element-wise multiplication, and $W_o$ maps the memory to the student hidden space.

The original output head and softmax convert $\widetilde h_t$ into $\bar p_t$ at answer positions. Thinking positions retain $p_t$. We distill $\bar p_t$ against the teacher distribution $q_t$ using Eq.~\eqref{eq:opd}. This allows the answer loss to backpropagate through $m$ and $A$ to the student's thinking representations. On validation data, the measured KL divergence between the fused and unfused answer distributions is $1.8\times10^{-5}$ per token under identical prefixes.
Retaining RSG at inference yields nearly identical segmentation scores (details in the supplementary material).

\subsection{Optimization and Deployment}
\label{sec:optimization}

The final training objective is
\begin{equation}
    \mathcal L=
    \mathcal L_{\mathrm{OPD}}
    +\lambda_{\mathrm{sp}}\mathcal L_{\mathrm{sp}}
    +\lambda_{\mathrm{proto}}\mathcal L_{\mathrm{proto}},
\label{eq:total_loss}
\end{equation}
where $\lambda_{\mathrm{sp}}$ and $\lambda_{\mathrm{proto}}$ weight the auxiliary losses.

At inference, we remove the teacher and RSG. The student generates a response $y$ from $x_S=(I,q)$ alone. We parse the predicted boxes and point prompts from $y^{\mathrm{ans}}$. The frozen segmenter $S$ generates a mask for each target. Their union forms the final prediction $\hat M$. RSG affects the student through parameter updates during training. Spatial routing, prototype alignment, and memory fusion are not executed during deployment.

\section{Experiments}
\label{sec:exp}

\begin{table*}[t]
\centering
\caption{\textbf{Comparison on ReasonSeg.}
Best and second-best results within each group are in \best{bold} and \second{underlined}.}
\label{tab:main}
\small
\setlength{\tabcolsep}{6pt}
\begin{tabular}{lll cc cc}
\toprule
\multirow{2}{*}{Method} & \multirow{2}{*}{Venue} & \multirow{2}{*}{Base model} & \multicolumn{2}{c}{Validation} & \multicolumn{2}{c}{Test} \\
\cmidrule(lr){4-5}\cmidrule(lr){6-7}
 & & & gIoU$\uparrow$ & cIoU$\uparrow$ & gIoU$\uparrow$ & cIoU$\uparrow$ \\
\midrule
Seg-Zero-3B~\cite{liu2025segzero} & arXiv 2025 & Qwen2.5-VL-3B & 58.2 & 53.1 & 56.1 & 48.6 \\
VisionReasoner-3B~\cite{liu2025visionreasoner} & ICLR 2026 & Qwen2.5-VL-3B & 61.7 & 54.2 & 58.0 & 51.2 \\
PixelThink-3B~\cite{wang2025pixelthink} & ICML 2026 & Qwen2.5-VL-3B & 62.3 & 58.5 & 58.8 & 52.1 \\
RISE-3B~\cite{zhou2026rise} & AAAI 2026 & Qwen2.5-VL-3B & 52.6 & 43.1 & 52.9 & 45.1 \\
CoPRS-3B~\cite{lu2026coprs} & ICLR 2026 & Qwen2.5-VL-3B & 61.3 & \second{60.6} & 57.8 & 52.7 \\
DR$^2$Seg-3B~\cite{he2026dr2seg} & ICML 2026 & Qwen2.5-VL-3B & 65.5 & 56.8 & \second{60.2} & \second{55.0} \\
DGSeg-3B~\cite{zeng2026dgseg} & ECCV 2026 & Qwen2.5-VL-3B & \second{66.0} & 58.3 & 60.0 & 50.3 \\
\rowcolor{oursrow}
\textbf{\method-3B (ours)} & -- & Qwen2.5-VL-3B & \best{70.8} & \best{68.5} & \best{62.9} & \best{57.9} \\
\midrule
SeGDeP-4B~\cite{zhao2026segdep} & arXiv 2026 & Qwen3-VL-4B & 66.0 & 65.3 & 59.6 & 58.8 \\
LISA-13B~\cite{lai2024lisa} & CVPR 2024 & Llama2-13B & -- & -- & 51.5 & 51.3 \\
CoReS-13B~\cite{bao2024cores} & ECCV 2024 & LLaVA-1.5-13B & 68.1 & -- & 65.5 & -- \\
SegLLM-7B~\cite{wang2025segllm} & ICLR 2025 & LLaVA-1.5-7B & 57.2 & 54.3 & 52.4 & 48.4 \\
READ-13B~\cite{qian2025read} & CVPR 2025 & LLaVA-1.5-13B & -- & -- & 62.2 & 62.8 \\
RSVP-GPT~\cite{lu2025rsvp} & ACL 2025 & GPT-4o & 64.7 & 63.1 & 60.3 & 60.0 \\
Seg-Zero-7B~\cite{liu2025segzero} & arXiv 2025 & Qwen2.5-VL-7B & 62.6 & 62.0 & 57.5 & 52.0 \\
VisionReasoner-7B~\cite{liu2025visionreasoner} & ICLR 2026 & Qwen2.5-VL-7B & 66.3 & -- & 63.6 & -- \\
CoPRS-7B~\cite{lu2026coprs} & ICLR 2026 & Qwen2.5-VL-7B & 65.2 & 64.5 & 59.8 & 55.1 \\
DPAD-7B~\cite{yang2026dpad} & CVPR 2026 & Qwen2.5-VL-7B & 63.1 & 61.2 & 60.8 & 57.5 \\
RISE-7B~\cite{zhou2026rise} & AAAI 2026 & Qwen2.5-VL-7B & 62.0 & 55.3 & 58.7 & 52.5 \\
SegCompass-7B~\cite{lu2026segcompass} & CVPR 2026 & Qwen2.5-VL-7B & 66.6 & \second{66.3} & 64.0 & \second{64.8} \\
DR$^2$Seg-7B~\cite{he2026dr2seg} & ICML 2026 & Qwen2.5-VL-7B & 67.5 & 60.0 & 64.8 & 62.8 \\
DGSeg-7B~\cite{zeng2026dgseg} & ECCV 2026 & Qwen2.5-VL-7B & \second{69.6} & 65.5 & 67.3 & 63.6 \\
Dr.Seg-7B~\cite{sun2026drseg} & arXiv 2026 & Qwen2.5-VL-7B & 67.8 & -- & 65.6 & -- \\
StAR-8B~\cite{yun2026star} & ECCV 2026 & Qwen3-VL-8B & -- & -- & \second{68.6} & 60.2 \\
\rowcolor{oursrow}
\textbf{\method-4B (ours)} & -- & Qwen3.5-4B & \best{75.3} & \best{71.6} & \best{70.7} & \best{65.9} \\
\bottomrule
\end{tabular}
\end{table*}

\subsection{Experimental Setup}
\label{sec:setup}

\paragraph{Datasets and metrics.}

Datasets from RefCOCOg and VisionReasoner are adopted for training, while ReasonSeg is excluded from training. Evaluations are conducted on the validation and test sets of ReasonSeg. Referring segmentation performance is further assessed on RefCOCO, RefCOCO+, and RefCOCOg. Following the evaluation protocol of LISA, gIoU and cIoU are adopted as evaluation metrics.

\paragraph{Implementation details.}

Qwen2.5-VL-3B and Qwen3.5-4B are employed as student models. Configurations of teacher models are provided in~\cref{tab:general}. The results demonstrate that performance gains are not depend on a specific teacher model. None of the teacher models have been exposed to the ReasonSeg dataset. The AdamW optimizer is utilized with a learning rate of \(10^{-6}\) and linear learning rate decay. The global gradient norm is clipped to 1.0. Comparisons are performed against two groups of reasoning segmentation methods (\cref{tab:main}). The first group consists of approaches built upon the same Qwen2.5-VL-3B backbone as \method-3B. The second group covers larger models ranging from 4B to 13B parameters, as well as the GPT-4o-based RSVP-GPT~\cite{lu2025rsvp}.

\subsection{Main Results}
\label{sec:main}

With the same Qwen2.5-VL-3B backbone as all 3B baselines, \method-3B is best on all four metrics of \cref{tab:main}, exceeding the strongest competitor by 4.8 gIoU and 7.9 cIoU on val and by 2.7 and 2.9 on test.
\method-4B is best among all compared methods, including substantially larger 7B--13B models. It reaches 70.7 gIoU and 65.9 cIoU on the test set, outperforming StAR-8B by 2.1 and 5.7 points, and SegCompass-7B by 6.7 and 1.1 points, respectively, despite using roughly half their parameters. The advantage is also consistent on validation, where \method-4B leads the strongest competitors by 5.7 gIoU and 5.3 cIoU.

\begin{figure*}[t]
\centering
\includegraphics[width=\textwidth]{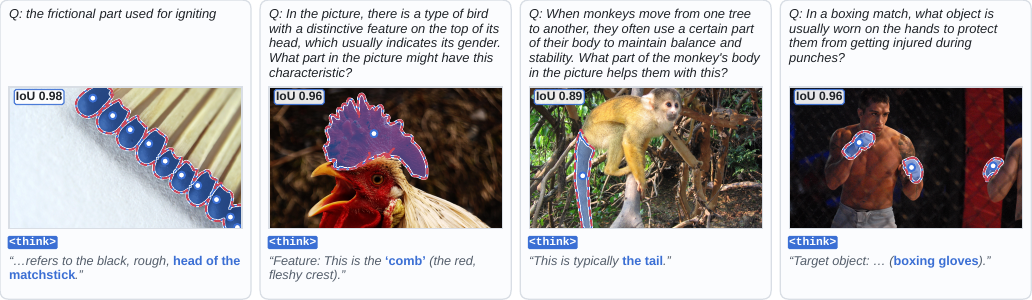}
\caption{\textbf{Qualitative results of \method-4B on ReasonSeg test.}
Blue: predicted mask; white dots: predicted points; dashed red: ground truth. Below: a verbatim excerpt of the reasoning, with the phrase naming the target in blue.}
\label{fig:qual}
\end{figure*}

\Cref{fig:teaser}a shows that existing methods can misidentify targets or localize them incorrectly, whereas \method's boxes match the targets named in its reasoning.
\Cref{fig:qual} shows accurate localization of fine-grained parts and multiple instances, including a match head, a bird's comb, and a monkey's tail.
The supplementary material provides additional examples with reasoning traces and predicted answers.

\subsection{Localization and Error Analysis}
\label{sec:analysis}

\begin{table}[t]
\centering
\caption{\textbf{Oracle analysis} on ReasonSeg val: the predicted box, point, or both are replaced by the ground truth before SAM2.
Both models are trained with RL on the final answer; GRPO-4B uses our student and training data and is the RL baseline of our training. Small numbers: gain over the prediction.}
\label{tab:oracle}
\small
\setlength{\tabcolsep}{4pt}
\newcommand{\dg}[1]{\,{\scriptsize #1}}
\begin{tabular}{cc ll ll}
\toprule
\multirow{2}{*}{Box} & \multirow{2}{*}{Point} & \multicolumn{2}{c}{Seg-Zero-3B} & \multicolumn{2}{c}{GRPO-4B} \\
\cmidrule(lr){3-4}\cmidrule(lr){5-6}
 & & gIoU & cIoU & gIoU & cIoU \\
\midrule
Pred. & Pred. & 58.2 & 53.1 & 66.2 & 55.5 \\
Pred. & GT & 63.0\dg{+4.8} & 59.5\dg{+6.4} & 67.5\dg{+1.3} & 59.4\dg{+3.9} \\
GT & Pred. & 74.6\dg{\textbf{+16.4}} & 63.5\dg{\textbf{+10.4}} & 78.3\dg{\textbf{+12.1}} & 71.5\dg{\textbf{+16.0}} \\
GT & GT & 83.8\dg{+25.6} & 81.1\dg{+28.0} & 83.8\dg{+17.6} & 81.1\dg{+25.6} \\
\bottomrule
\end{tabular}
\end{table}

\begin{figure}[t]
\centering
\includegraphics[width=\linewidth]{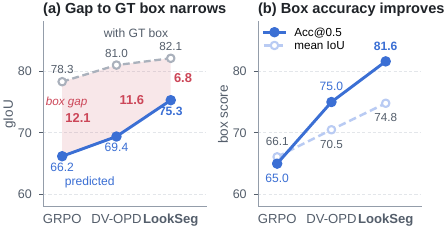}
\caption{\textbf{Our training narrows the box gap} (ReasonSeg val, same 4B student and training data).
(a) gIoU with the predicted and the ground-truth box; the band is the gIoU lost to the box.
(b) Accuracy of the predicted box: Acc@0.5 (box IoU $\ge0.5$) and mean box IoU.}
\label{fig:boxgap}
\end{figure}

\begin{figure*}[t]
\centering
\includegraphics[width=\textwidth]{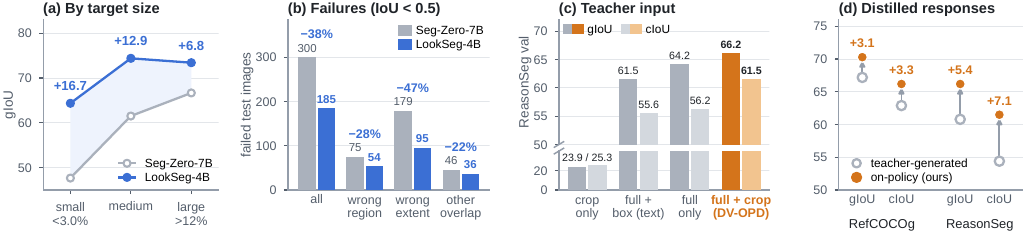}
\caption{\textbf{Gain analysis and \dvopd design choices.}
(a, b) \method-4B vs.\ Seg-Zero-7B on ReasonSeg test: gIoU by target size and failures (IoU $<0.5$) by type.
(c, d) \dvopd without RSG (Qwen2.5-VL-3B student, Dr.Seg-7B teacher): teacher input (ReasonSeg val) and distilled responses.}
\label{fig:analysis}
\end{figure*}

\paragraph{Reasoning--localization gap.}
\Cref{tab:oracle} identifies box prediction as a major bottleneck in reasoning segmentation.
Replacing predicted boxes with ground truth improves Seg-Zero-3B by 16.4 gIoU points, compared with 4.8 for point replacement.
GRPO-4B shows a similar pattern, gaining 12.1 points from box replacement.
A ground-truth box also corrects a wrongly chosen target, so this gap measures the cost of box prediction rather than the disconnect alone.

Under the same backbone and training data, \dvopd improves performance with both predicted and ground-truth boxes (\cref{fig:boxgap}).
Yet their performance gap remains nearly unchanged, from 12.1 to 11.6 points.
RSG reduces this gap to 6.8 points (41\%) and improves box accuracy and mean IoU.
These results support explicitly linking reasoning representations to image regions to provide more direct spatial guidance for fine-grained localization.

\paragraph{Gain distribution.}
We rerun Seg-Zero-7B locally and compare its predictions with those of \method-4B on the same test images.
Our rerun achieves 58.6 gIoU on ReasonSeg test, whereas \cref{tab:main} reports its published result (57.5).
The gain grows as the target shrinks, from 6.8 gIoU on the largest third of targets to 16.7 on the smallest third, which cover less than 3.0\% of the image (\cref{fig:analysis}a).
\method achieves consistent gains across all three size groups, demonstrating its effectiveness across target scales and its particular strength in localizing small regions.
Failures (IoU $<0.5$) drop by 38\%, with masks of a wrong extent reduced by 47\% and masks on a wrong region by 28\% (\cref{fig:analysis}b).
The net reduction in wrong-extent errors accounts for 84 of the 115 fewer failures, indicating that better spatial coverage contributes substantially to the lower failure rate.
\Cref{fig:qual} shows the same behavior on parts and multiple instances: the reasoning names the target, and the segmented region matches it.

\subsection{Ablation Studies}
\label{sec:ablation}

\begin{figure}[!t]
\centering
\includegraphics[width=\linewidth]{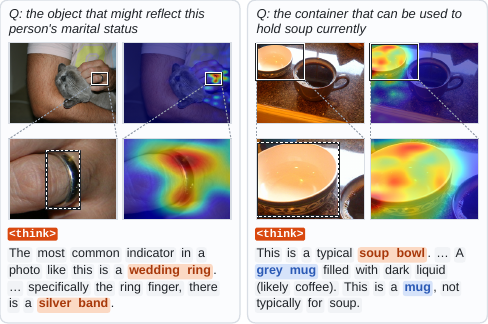}
\caption{\textbf{RSG routing follows the reasoning} (ReasonSeg val).
Warmer colors: higher weights; dashed boxes: ground truth.
Bottom row: zoomed views.
Orange/blue text: target/ruled-out object.}
\label{fig:router}
\end{figure}

\paragraph{Component ablation.}
\Cref{tab:ablation} adds the two components of \method in turn.
\dvopd lifts the base model by 38.0 gIoU on val and 37.5 on test, so dense supervision from a privileged teacher along student-generated trajectories already teaches most of the task.
RSG adds a further 5.9 gIoU on val and 2.9 on test although it is removed at test time, so the gain is carried by the student's own states. Supervising the routing map alone yields most of this gain; routing with the reasoning instead of the prompt adds 1.4 gIoU on val and 1.6 on test, and the full design adds 0.8 and 1.3 over the spatial loss alone (details in the supplementary material).
These RSG gains come mainly from the box: on val, the fraction of predicted boxes with IoU $\ge0.5$ rises from 75.0\% to 81.6\%, whereas gIoU with the ground-truth box changes only from 81.0 to 82.1 (\cref{fig:boxgap}).

The router is used only during training, so \cref{fig:router} shows what RSG supervises rather than how the deployed student computes.
The routing map follows the reasoning to the target: it peaks on the wedding ring inferred from a query about marital status, and covers the soup bowl while leaving the ruled-out mug dark.
Over the val set, 43.7\% of the map falls inside the ground-truth boxes, which cover only 24.7\% of the image, and attaching the router and memory at inference leaves 97\% of the answers unchanged, so what RSG trains stays in the student.

\paragraph{Teacher input.}
We study the two design choices of \dvopd with a Qwen2.5-VL-3B student, a Dr.Seg-7B teacher, and no RSG.
\Cref{fig:analysis}c, which motivates the dual-view teacher (\cref{sec:dvopd}), compares four teacher inputs.
Giving the teacher the ground-truth box as text yields a weaker student than the full image alone (61.5 vs.\ 64.2 gIoU), since the teacher can copy the coordinates instead of locating the target, and showing only the crop collapses the student to 23.9 gIoU, since the teacher loses the full-image frame.
The dual view keeps this frame, contains no coordinates, and shows the target magnified; its student is the best, 2.0 gIoU and 5.3 cIoU above the full-image-only student.

\paragraph{Distillation trajectories.}
Both variants in \cref{fig:analysis}d use the same dual-view teacher and the same token-level JSD; only the sequence on which the divergence is computed changes.
Training on teacher-generated responses conditions the student on prefixes it would not produce itself, so at test time its own errors lead it into states that were never supervised~\cite{ross2011dagger}.
Distilling on the student's own responses instead of the teacher's improves gIoU by 3.1 on RefCOCOg and 5.4 on ReasonSeg, and cIoU by 3.3 and 7.1 (\cref{fig:analysis}d).
The gain is larger on ReasonSeg, from which no training sample is drawn, consistent with on-policy supervision correcting the student's errors in the states it actually reaches.

\begin{table}[!t]
\centering
\caption{\textbf{Component ablation} on ReasonSeg (Qwen3.5-4B student). RSG is removed at test time.}
\label{tab:ablation}
\small
\setlength{\tabcolsep}{3.6pt}
\begin{tabular}{ccc cccc}
\toprule
\multirow{2}{*}{Baseline} & \multirow{2}{*}{\dvopd} & \multirow{2}{*}{RSG} & \multicolumn{2}{c}{Val} & \multicolumn{2}{c}{Test} \\
\cmidrule(lr){4-5}\cmidrule(lr){6-7}
 & & & gIoU & cIoU & gIoU & cIoU \\
\midrule
\cmark & & & 31.4 & 38.3 & 30.3 & 39.4 \\
\cmark & \cmark & & 69.4 & 63.1 & 67.8 & 60.5 \\
\rowcolor{oursrow}
\cmark & \cmark & \cmark & \textbf{75.3} & \textbf{71.6} & \textbf{70.7} & \textbf{65.9} \\
\bottomrule
\end{tabular}
\end{table}

\subsection{Generalization}
\label{sec:general}

\begin{table}[t]
\centering
\caption{\textbf{Different teacher--student pairs} on ReasonSeg test, with the full \method framework.}
\label{tab:general}
\small
\setlength{\tabcolsep}{4pt}
\begin{tabular}{llcc}
\toprule
Teacher & Student & gIoU$\uparrow$ & cIoU$\uparrow$ \\
\midrule
Dr.Seg-7B~\cite{sun2026drseg} & Qwen2.5-VL-3B & 62.9 & 57.9 \\
Seg-Zero-7B~\cite{liu2025segzero} & Qwen2.5-VL-3B & 59.2 & 51.4 \\
Seg-Zero-7B~\cite{liu2025segzero} & Seg-Zero-3B & 57.5 & 51.3 \\
Qwen3.5-35B (GRPO) & Qwen3.5-4B & 70.7 & 65.9 \\
\bottomrule
\end{tabular}
\end{table}

\paragraph{Teacher--student configurations.}
\Cref{tab:general} varies the teacher and the student initialization while keeping the full \method framework.
With Seg-Zero-7B as the teacher, the Qwen2.5-VL-3B student reaches 59.2 gIoU, 3.1 above the RL-trained Seg-Zero-3B (56.1), and the stronger Dr.Seg-7B teacher raises it to 62.9.
Starting from Seg-Zero-3B itself still improves it by 1.4 gIoU and 2.7 cIoU, and the Qwen3.5 pair yields our 4B model, so the gains hold across teachers, student initializations, and model families.

\begin{table}[t]
\centering
\caption{\textbf{Referring segmentation} (cIoU). MLLM-based methods use Qwen2.5-VL-3B.
Best and second-best results are in \best{bold} and \second{underlined}.}
\label{tab:refcoco}
\small
\setlength{\tabcolsep}{5pt}
\begin{tabular}{lccc}
\toprule
\multirow{2}{*}{Method} & RefCOCO & RefCOCO+ & RefCOCOg \\
 & testA & testA & test \\
\midrule
LAVT~\cite{yang2022lavt} & 75.8 & 68.4 & 62.1 \\
ReLA~\cite{liu2023gres} & 76.5 & 71.0 & 66.0 \\
\midrule
Seg-Zero~\cite{liu2025segzero} & \second{79.3} & \second{73.7} & 71.5 \\
Seg-R1~\cite{you2025segr1} & 76.0 & 66.8 & 67.9 \\
RISE~\cite{zhou2026rise} & 76.5 & 72.1 & 68.9 \\
PixelThink~\cite{wang2025pixelthink} & 78.7 & 72.9 & 72.2 \\
DGSeg~\cite{zeng2026dgseg} & 78.9 & \best{74.5} & \second{72.3} \\
\rowcolor{oursrow}
\textbf{\method-3B (ours)} & \best{79.6} & 72.3 & \best{74.5} \\
\bottomrule
\end{tabular}
\end{table}

\paragraph{Referring segmentation.}
\Cref{tab:refcoco} reports referring segmentation results on RefCOCO, RefCOCO+~\cite{kazemzadeh2014referitgame,yu2016refcoco}, and RefCOCOg~\cite{mao2016refcocog}.
Following Seg-Zero~\cite{liu2025segzero}, we train on RefCOCOg and additionally evaluate transfer to RefCOCO and RefCOCO+.
\method-3B achieves the highest cIoU among the compared methods on RefCOCO testA (79.6) and RefCOCOg test (74.5).
These results exceed the strongest competing scores by 0.3 and 2.2 percentage points, respectively, showing gains on both the training-source benchmark and a transfer benchmark.

\section{Conclusion}
\label{sec:conclusion}

We propose \method, a training framework for reasoning segmentation.
It consists of Dual-View On-Policy Distillation (DV-OPD) and Reasoning-Guided Spatial Grounding (RSG).
DV-OPD provides distribution supervision for reasoning and localization outputs.
RSG connects the student's reasoning with target localization.
Ablation experiments show that RSG improves segmentation performance on top of DV-OPD.
At deployment, the teacher and RSG are removed.
Only the trained student and frozen segmenter are used for prediction.
 
Different visual reasoning strategies could further enhance the pipeline's ability to interpret complex scenes~\cite{ke2026view2space,Ke_2025_dwim,chen2026seek,ke2024hydra,ke2026senseweather}.
The results show that \method outperforms the compared methods on both the validation and test sets, including models with 7B--13B parameters.
RSG narrows the reasoning--localization gap, but localization errors persist even when the reasoning identifies the correct target.
Mask quality depends on the frozen SAM2, which produces imperfect masks even with ground-truth prompts.
Future work could improve spatial grounding and mask prediction while
exploring additional visual cues~\cite{lin2025rgb2pol,lin2026polarscale,yuan2025ising}
and multiple plausible interpretations of ambiguous
queries~\cite{chen2025hypospace}.

{\small
\bibliographystyle{ieeenat_fullname}
\bibliography{main}

@inproceedings{lai2024lisa,
  title     = {{LISA}: Reasoning Segmentation via Large Language Model},
  author    = {Lai, Xin and Tian, Zhuotao and Chen, Yukang and Li, Yanwei and Yuan, Yuhui and Liu, Shu and Jia, Jiaya},
  booktitle = {CVPR},
  year      = {2024}
}

@inproceedings{xia2024gsva,
  title     = {{GSVA}: Generalized Segmentation via Multimodal Large Language Models},
  author    = {Xia, Zhuofan and Han, Dongchen and Han, Yizeng and Pan, Xuran and Song, Shiji and Huang, Gao},
  booktitle = {CVPR},
  year      = {2024}
}

@inproceedings{rasheed2024glamm,
  title     = {{GLaMM}: Pixel Grounding Large Multimodal Model},
  author    = {Rasheed, Hanoona and Maaz, Muhammad and Shaji, Sahal and Shaker, Abdelrahman and Khan, Salman and Cholakkal, Hisham and Anwer, Rao M. and Xing, Eric and Yang, Ming-Hsuan and Khan, Fahad S.},
  booktitle = {CVPR},
  year      = {2024}
}

@inproceedings{wang2025segllm,
  title={Segllm: Multi-round reasoning segmentation with large language models},
  author={Wang, XuDong and Zhang, Shaolun and Li, Shufan and Li, Kehan and Kallidromitis, Konstantinos and Kato, Yusuke and Kozuka, Kazuki and others},
  booktitle={International Conference on Learning Representations},
  volume={2025},
  pages={56526--56547},
  year={2025}
}

@inproceedings{qian2025read,
  title={Reasoning to attend: Try to understand how< seg> token works},
  author={Qian, Rui and Yin, Xin and Dou, Dejing},
  booktitle={2025 IEEE/CVF Conference on Computer Vision and Pattern Recognition (CVPR)},
  pages={24722--24731},
  year={2025},
  organization={IEEE}
}

@inproceedings{bao2024cores,
  title     = {{CoReS}: Orchestrating the Dance of Reasoning and Segmentation},
  author    = {Bao, Xiaoyi and others},
  booktitle = {ECCV},
  year      = {2024}
}

@article{liu2025segzero,
  title   = {{Seg-Zero}: Reasoning-Chain Guided Segmentation via Cognitive Reinforcement},
  author  = {Liu, Yuqi and Peng, Bohao and Zhong, Zhisheng and Yue, Zihao and Lu, Fanbin and Yu, Bei and Jia, Jiaya},
  journal = {arXiv preprint arXiv:2503.06520},
  year    = {2025}
}

@inproceedings{liu2025visionreasoner,
  title={Visionreasoner: Unified reasoning-integrated visual perception via reinforcement learning},
  author={Liu, Yuqi and Qu, Tianyuan and Zhong, Zhisheng and Peng, Bohao and Liu, Shu and Yu, Bei and Jia, Jiaya},
  booktitle={International Conference on Learning Representations},
  volume={2026},
  pages={94069--94086},
  year={2026}
}

@article{wang2025pixelthink,
  title={Pixelthink: Towards efficient chain-of-pixel reasoning},
  author={Wang, Song and Fang, Gongfan and Kong, Lingdong and Li, Xiangtai and Xu, Jianyun and Yang, Sheng and Li, Qiang and Zhu, Jianke and Wang, Xinchao},
  journal={arXiv preprint arXiv:2505.23727},
  year={2025}
}

@inproceedings{lu2026coprs,
  title     = {{CoPRS}: Learning Positional Prior from Chain-of-Thought for Reasoning Segmentation},
  author    = {Lu, Zhenyu and others},
  booktitle = {ICLR},
  year      = {2026}
}

@inproceedings{he2026dr2seg,
  title     = {{DR$^2$Seg}: Decomposed Two-Stage Rollouts for Efficient Reasoning Segmentation in Multimodal Large Language Models},
  author    = {He, Yulin and Chen, Wei and others},
  booktitle = {ICML},
  year      = {2026}
}

@inproceedings{zeng2026dgseg,
  title     = {{DGSeg}: Dynamic Gating of Semantic-Spatial Guided Predictions for Reasoning Segmentation},
  author    = {Zeng, Ruizhe and Cao, Siyu and Zhang, Lu and Liu, Zhiyong},
  booktitle = {ECCV},
  year      = {2026}
}

@article{zhao2026segdep,
  title={SeGDeP: Semantic-and Geometric-Aware Decoupled Prompts for Reasoning Segmentation},
  author={Zhao, Linnan and Liu, Xu and Li, Lingling and Jiao, Licheng and Liu, Fang and Ma, Wenping},
  journal={arXiv preprint arXiv:2609.08867},
  year={2026}
}

@inproceedings{yang2026dpad,
  title     = {Discriminative Perception via Anchored Description for Reasoning Segmentation},
  author    = {Yang, Tao and Zhou, Qing and Li, Yanliang and Wang, Qi},
  booktitle = {CVPR},
  year      = {2026}
}

@inproceedings{lu2026segcompass,
  title     = {{SegCompass}: Exploring Interpretable Alignment with Sparse Autoencoders for Enhanced Reasoning Segmentation},
  author    = {Lu, Zhenyu and others},
  booktitle = {CVPR},
  year      = {2026}
}

@inproceedings{yun2026star,
  title     = {{StAR}: Segment Anything Reasoner},
  author    = {Yun, Seokju and Lee, Dongheon and Bae, Noori and Jun, Jaesung and Cho, Chanseul and Ro, Youngmin},
  booktitle = {ECCV},
  year      = {2026}
}

@inproceedings{lu2025rsvp,
  title     = {{RSVP}: Reasoning Segmentation via Visual Prompting and Multi-modal Chain-of-Thought},
  author    = {Lu, Yi and others},
  booktitle = {ACL},
  year      = {2025}
}

@inproceedings{kirillov2023sam,
  title     = {Segment Anything},
  author    = {Kirillov, Alexander and Mintun, Eric and Ravi, Nikhila and Mao, Hanzi and Rolland, Chloe and Gustafson, Laura and Xiao, Tete and Whitehead, Spencer and Berg, Alexander C. and Lo, Wan-Yen and Doll{\'a}r, Piotr and Girshick, Ross},
  booktitle = {ICCV},
  year      = {2023}
}

@inproceedings{ravi2025sam2,
  title     = {{SAM} 2: Segment Anything in Images and Videos},
  author    = {Ravi, Nikhila and Gabeur, Valentin and Hu, Yuan-Ting and Hu, Ronghang and Ryali, Chaitanya and Ma, Tengyu and Khedr, Haitham and R{\"a}dle, Roman and Rolland, Chloe and Gustafson, Laura and others},
  booktitle = {ICLR},
  year      = {2025}
}

@article{yang2025qwen3,
  title   = {{Qwen3} Technical Report},
  author  = {Yang, An and others},
  journal = {arXiv preprint arXiv:2505.09388},
  year    = {2025}
}

@article{shao2024deepseekmath,
  title   = {{DeepSeekMath}: Pushing the Limits of Mathematical Reasoning in Open Language Models},
  author  = {Shao, Zhihong and Wang, Peiyi and Zhu, Qihao and Xu, Runxin and Song, Junxiao and Bi, Xiao and Zhang, Haowei and Zhang, Mingchuan and Li, Y. K. and Wu, Y. and Guo, Daya},
  journal = {arXiv preprint arXiv:2402.03300},
  year    = {2024}
}

@article{guo2025deepseekr1,
  title   = {{DeepSeek-R1}: Incentivizing Reasoning Capability in {LLMs} via Reinforcement Learning},
  author  = {{DeepSeek-AI}},
  journal = {arXiv preprint arXiv:2501.12948},
  year    = {2025}
}

@article{hinton2015distilling,
  title   = {Distilling the Knowledge in a Neural Network},
  author  = {Hinton, Geoffrey and Vinyals, Oriol and Dean, Jeff},
  journal = {arXiv preprint arXiv:1503.02531},
  year    = {2015}
}

@inproceedings{agarwal2024gkd,
  title     = {On-Policy Distillation of Language Models: Learning from Self-Generated Mistakes},
  author    = {Agarwal, Rishabh and Vieillard, Nino and Zhou, Yongchao and Stanczyk, Piotr and Garea, Sabela Ramos and Geist, Matthieu and Bachem, Olivier},
  booktitle = {ICLR},
  year      = {2024}
}

@inproceedings{gu2024minillm,
  title     = {{MiniLLM}: Knowledge Distillation of Large Language Models},
  author    = {Gu, Yuxian and Dong, Li and Wei, Furu and Huang, Minlie},
  booktitle = {ICLR},
  year      = {2024}
}

@inproceedings{ross2011dagger,
  title     = {A Reduction of Imitation Learning and Structured Prediction to No-Regret Online Learning},
  author    = {Ross, St{\'e}phane and Gordon, Geoffrey and Bagnell, Drew},
  booktitle = {AISTATS},
  year      = {2011}
}

@article{vapnik2009lupi,
  title   = {A New Learning Paradigm: Learning Using Privileged Information},
  author  = {Vapnik, Vladimir and Vashist, Akshay},
  journal = {Neural Networks},
  volume  = {22},
  number  = {5--6},
  pages   = {544--557},
  year    = {2009}
}

@inproceedings{lopezpaz2016unifying,
  title     = {Unifying Distillation and Privileged Information},
  author    = {Lopez-Paz, David and Bottou, L{\'e}on and Sch{\"o}lkopf, Bernhard and Vapnik, Vladimir},
  booktitle = {ICLR},
  year      = {2016}
}

@article{yuan2026visionopd,
  title   = {{Vision-OPD}: Learning to See Fine Details for Multimodal {LLMs} via On-Policy Self-Distillation},
  author  = {Yuan, Qianhao and Lou, Jie and Yu, Xing and Lin, Hongyu and Sun, Le and Han, Xianpei and Lu, Yaojie},
  journal = {arXiv preprint arXiv:2605.18740},
  year    = {2026}
}

@article{aniri2026opdv,
  title   = {{OPD-V}: Visual On-Policy Self-Distillation with Modality Balance},
  author  = {{Aniri} and Bi, Jinhe and Liao, Peng and Jin, Zengjie and Tresp, Volker and Shen, Fei and Ma, Yunpu and Chua, Tat-Seng},
  journal = {arXiv preprint arXiv:2608.05131},
  year    = {2026}
}

@inproceedings{mao2016refcocog,
  title     = {Generation and Comprehension of Unambiguous Object Descriptions},
  author    = {Mao, Junhua and Huang, Jonathan and Toshev, Alexander and Camburu, Oana and Yuille, Alan L. and Murphy, Kevin},
  booktitle = {CVPR},
  year      = {2016}
}

@inproceedings{yang2022lavt,
  title     = {{LAVT}: Language-Aware Vision Transformer for Referring Image Segmentation},
  author    = {Yang, Zhao and Wang, Jiaqi and Tang, Yansong and Chen, Kai and Zhao, Hengshuang and Torr, Philip H. S.},
  booktitle = {CVPR},
  year      = {2022}
}

@inproceedings{liu2023gres,
  title     = {{GRES}: Generalized Referring Expression Segmentation},
  author    = {Liu, Chang and Ding, Henghui and Jiang, Xudong},
  booktitle = {CVPR},
  year      = {2023}
}

@inproceedings{kazemzadeh2014referitgame,
  title     = {{ReferItGame}: Referring to Objects in Photographs of Natural Scenes},
  author    = {Kazemzadeh, Sahar and Ordonez, Vicente and Matten, Mark and Berg, Tamara},
  booktitle = {EMNLP},
  year      = {2014}
}

@inproceedings{yu2016refcoco,
  title     = {Modeling Context in Referring Expressions},
  author    = {Yu, Licheng and Poirson, Patrick and Yang, Shan and Berg, Alexander C. and Berg, Tamara L.},
  booktitle = {ECCV},
  year      = {2016}
}

@article{you2025segr1,
  title   = {{Seg-R1}: Segmentation Can Be Surprisingly Simple with Reinforcement Learning},
  author  = {You, Zuyao and Wu, Zuxuan},
  journal = {arXiv preprint arXiv:2506.22624},
  year    = {2025}
}

@article{sun2026drseg,
  title   = {{Dr. Seg}: Revisiting {GRPO} Training for Visual Large Language Models through Perception-Oriented Design},
  author  = {Sun, Haoxiang and others},
  journal = {arXiv preprint arXiv:2603.00152},
  year    = {2026}
}

@inproceedings{ko2024distillm,
  title     = {{DistiLLM}: Towards Streamlined Distillation for Large Language Models},
  author    = {Ko, Jongwoo and Kim, Sungnyun and Chen, Tianyi and Yun, Se-Young},
  booktitle = {ICML},
  year      = {2024},
  pages     = {24872--24895},
  url       = {https://proceedings.mlr.press/v235/ko24c.html}
}

@inproceedings{xu2025speculative,
  title     = {Speculative Knowledge Distillation: Bridging the Teacher-Student Gap Through Interleaved Sampling},
  author    = {Xu, Wenda and Han, Rujun and Wang, Zifeng and Le, Long T. and Madeka, Dhruv and Li, Lei and Wang, William Yang and Agarwal, Rishabh and Lee, Chen-Yu and Pfister, Tomas},
  booktitle = {ICLR},
  year      = {2025},
  url       = {https://proceedings.iclr.cc/paper_files/paper/2025/hash/a2747a3844ca1e4667fbff3f558eb39b-Abstract-Conference.html}
}

@article{zhou2026rise, 
  title={Reasoning via Implicit Self-supervised Emergence for Instruction Segmentation}, 
  author={Zhou, Qing and Yang, Lichang and Jia, Yuyu and Gao, Junyu and Ni, Weiping and Wu, Junzheng and Wang, Qi}, 
  volume={40}, 
  number={16}, 
  journal={Proceedings of the AAAI Conference on Artificial Intelligence}, 
  year={2026},
  pages={13746-13754}
}

@inproceedings{du2026weatherreasonseg,
  author    = {Du, Wanjun and Yuan, Zifeng and Chen, Tingting and
               Ke, Fucai and Lin, Beibei and Zhang, Shunli},
  title     = {{WeatherReasonSeg}: A Benchmark for Weather-Aware
               Reasoning Segmentation in Visual Language Models},
  booktitle = {Computer Vision -- {ECCV} 2026},
  series    = {Lecture Notes in Computer Science},
  volume    = {17006},
  publisher = {Springer},
  year      = {2026},
  doi       = {10.1007/978-3-032-37020-4_1}
}

@inproceedings{lin2025rgb2pol,
  title     = {{RGB}-to-Polarization Estimation: A New Task and Benchmark Study},
  author    = {Lin, Beibei and Yuan, Zifeng and Chen, Tingting},
  booktitle = {NeurIPS},
  year      = {2025}
}

@inproceedings{lin2026polarscale,
  title     = {{PolarScale}: A Physics-Grounded Benchmark for Radiometrically Consistent {RGB}-to-{Stokes} Estimation},
  author    = {Lin, Beibei and Chen, Tingting and Zhang, Xin and Zhao, Wenhao and Li, Dongjun and Yuan, Zifeng},
  booktitle = {NeurIPS},
  year      = {2026}
}

@article{yuan2025ising,
  title   = {Tailored Polarization-Switchable {VCSEL} Arrays for Photonic {Ising} Computing},
  author  = {Yuan, Zifeng and Chen, Tingting and Zhang, Dewen and Gao, Yuan and Shan, Wenkai and Lin, Beibei and Danner, Aaron},
  journal = {Applied Physics Letters},
  volume  = {127},
  number  = {22},
  pages   = {221102},
  year    = {2025},
  doi     = {10.1063/5.0291349}
}

@inproceedings{chen2024dual,
  title={Dual-rain: Video rain removal using assertive and gentle teachers},
  author={Chen, Tingting and Lin, Beibei and Jin, Yeying and Yan, Wending and Ye, Wei and Yuan, Yuan and Tan, Robby T},
  booktitle={European Conference on Computer Vision},
  pages={127--143},
  year={2024},
  organization={Springer}
}

@article{lin2026geocomplete,
  title={Geocomplete: Geometry-aware diffusion for reference-driven image completion},
  author={Lin, Beibei and Chen, Tingting and Tan, Robby},
  journal={Advances in Neural Information Processing Systems},
  volume={38},
  pages={35238--35259},
  year={2026}
}

@article{chen2025hypospace,
  title={HypoSpace: A Diagnostic Benchmark for Set-Valued Hypothesis Generation under Underdetermination and Sublinear Coverage Bounds},
  author={Chen, Tingting and Lin, Beibei and Yuan, Zifeng and Zou, Qiran and He, Hongyu and Goyal, Anirudh and Ong, Yew-Soon and Liu, Dianbo},
  journal={arXiv preprint arXiv:2510.15614},
  year={2025}
}

@article{chen2025auto,
  title={Auto-Discovery-Bench: Diagnosing Structured State Tracking in Oracle-Guided Discovery},
  author={Chen, Tingting and Lin, Beibei and Anumasa, Srinivas and Shah, Vedant and Yuan, Zifeng and Zou, Qiran and Goyal, Anirudh and Liu, Dianbo},
  journal={arXiv preprint arXiv:2502.15224},
  year={2025}
}

@article{zou2026fml,
  title={FML-bench: A Controlled Study of AI Research Agent Strategies from the Perspective of Search Dynamics},
  author={Zou, Qiran and Lam, Hou Hei and Zhao, Wenhao and Chen, Tingting and Tang, Yiming and Yu, Samson and Zhu, Yingtao and Anumasa, Srinivas and Zhang, Zufeng and Zhang, Tianyi and others},
  journal={arXiv preprint arXiv:2605.17373},
  year={2026}
}

@article{ke2025explain,
  title={Explain before you answer: A survey on compositional visual reasoning},
  author={Ke, Fucai and Hsu, Joy and Cai, Zhixi and Ma, Zixian and Zheng, Xin and Wu, Xindi and Huang, Sukai and Wang, Weiqing and Haghighi, Pari Delir and Haffari, Gholamreza and others},
  journal={arXiv preprint arXiv:2508.17298},
  year={2025}
}

@inproceedings{ke2026view2space,
  title={View2space: Studying multi-view visual reasoning from sparse observations},
  author={Ke, Fucai and Cai, Zhixi and Li, Boying and Chen, Long and Lin, Beibei and Wang, Weiqing and Haghighi, Pari Delir and Haffari, Gholamreza and Rezatofighi, Hamid},
  booktitle={European Conference on Computer Vision},
  pages={520--538},
  year={2026},
  organization={Springer}
}

@inproceedings{ke2024hydra,
  title={Hydra: A hyper agent for dynamic compositional visual reasoning},
  author={Ke, Fucai and Cai, Zhixi and Jahangard, Simindokht and Wang, Weiqing and Haghighi, Pari Delir and Rezatofighi, Hamid},
  booktitle={European Conference on Computer Vision},
  pages={132--149},
  year={2024},
  organization={Springer}
}

@InProceedings{Ke_2025_dwim,
    author    = {Ke, Fucai and G, Vijay Kumar B and Leng, Xingjian and Cai, Zhixi and Khan, Zaid and Wang, Weiqing and Haghighi, Pari Delir and Rezatofighi, Hamid and Chandraker, Manmohan},
    title     = {DWIM: Towards Tool-aware Visual Reasoning via Discrepancy-aware Workflow Generation \& Instruct-Masking Tuning},
    booktitle = {Proceedings of the IEEE/CVF International Conference on Computer Vision (ICCV)},
    month     = {October},
    year      = {2025},
    pages     = {3378-3389}
}

@article{ke2026senseweather,
  title={SenseWeather: Multimodal Sensing for Robust Robotic Perception under Extreme Conditions},
  author={Ke, Fucai and Huang, Sukai and Hao, Junyi and Backman, Kal and Rastgoo, Naim and Haffari, Gholamreza and Rezatofighi, Hamid},
  journal={arXiv preprint arXiv:2610.14082},
  year={2026}
}

@article{chen2026seek,
  title={Seek-and-View Reasoning for Multi-View Spatial Understanding},
  author={Chen, Qixiang and Zhang, Cheng and Ke, Fucai and Fu, Chi-Wing and Cai, Jianfei and Ye, Jingwen},
  journal={arXiv preprint arXiv:2610.11810},
  year={2026}
}
}

\clearpage
\setcounter{section}{0}
\renewcommand{\thesection}{\Alph{section}}
\setcounter{figure}{0}
\renewcommand{\thefigure}{S\arabic{figure}}
\setcounter{table}{0}
\renewcommand{\thetable}{S\arabic{table}}
\setcounter{equation}{0}
\renewcommand{\theequation}{S\arabic{equation}}
\renewcommand{\theHsection}{supp.\Alph{section}}
\renewcommand{\theHfigure}{supp.\arabic{figure}}
\renewcommand{\theHtable}{supp.\arabic{table}}
\renewcommand{\theHequation}{supp.\arabic{equation}}

\flushbottom
\twocolumn[{
\begin{center}
{\Large\bfseries Supplementary Material\par}
\vspace{1em}

\centering
\includegraphics[width=\textwidth]{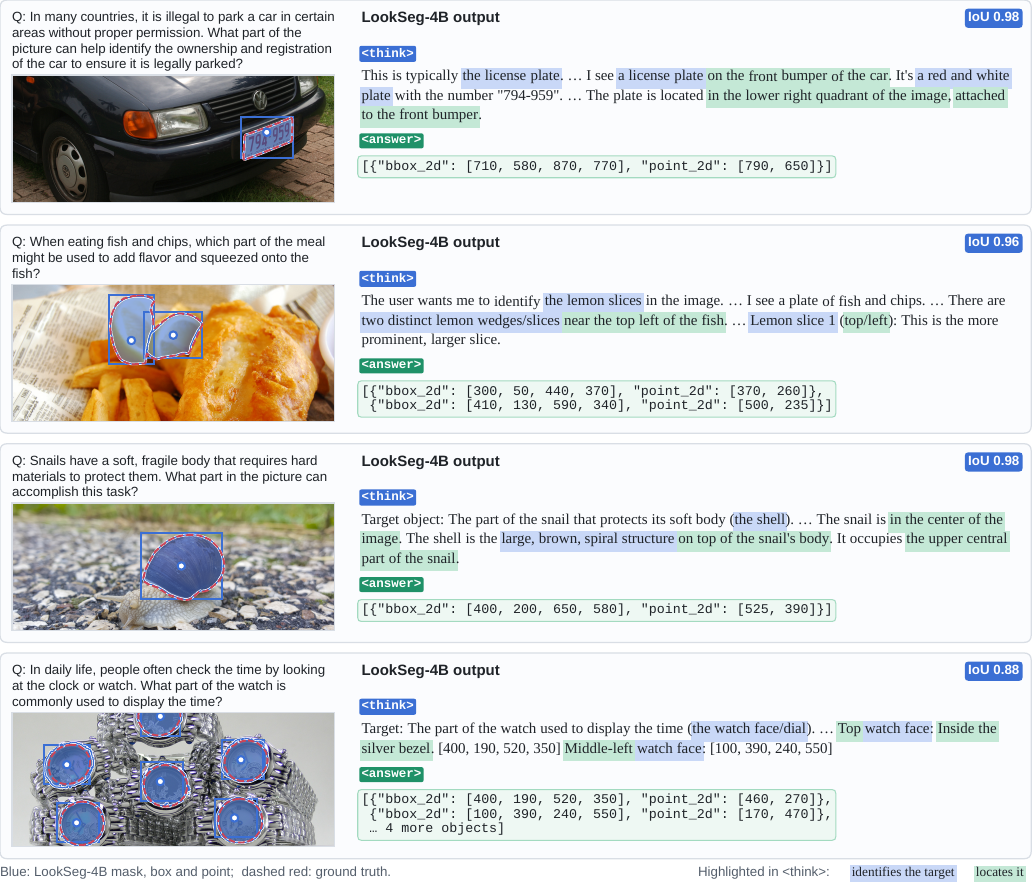}
\captionof{figure}{\textbf{Additional results of \method-4B on ReasonSeg test (1/2): parts and functions.} Left: the query, the prediction (blue), and the ground truth (dashed red). Right: an excerpt of the reasoning (``\dots'': omitted text) and the answer; words identifying the target are shown in blue, and words locating it are shown in green. For answers containing more than three objects, only the first two are shown.}
\label{fig:supp-qual}
\end{center}
\vspace{0.6em}
}]
This supplement presents additional qualitative results (\cref{supp:qual}), routing and reasoning analyses (\cref{supp:routing-analysis}), and additional quantitative results (\cref{supp:results}).
Method details, implementation settings, and derivations appear in \cref{supp:method,supp:impl,supp:deriv}, respectively.

\section{Additional Qualitative Results}
\label{supp:qual}
\begin{figure*}[p]
\centering
\includegraphics[width=0.94\textwidth]{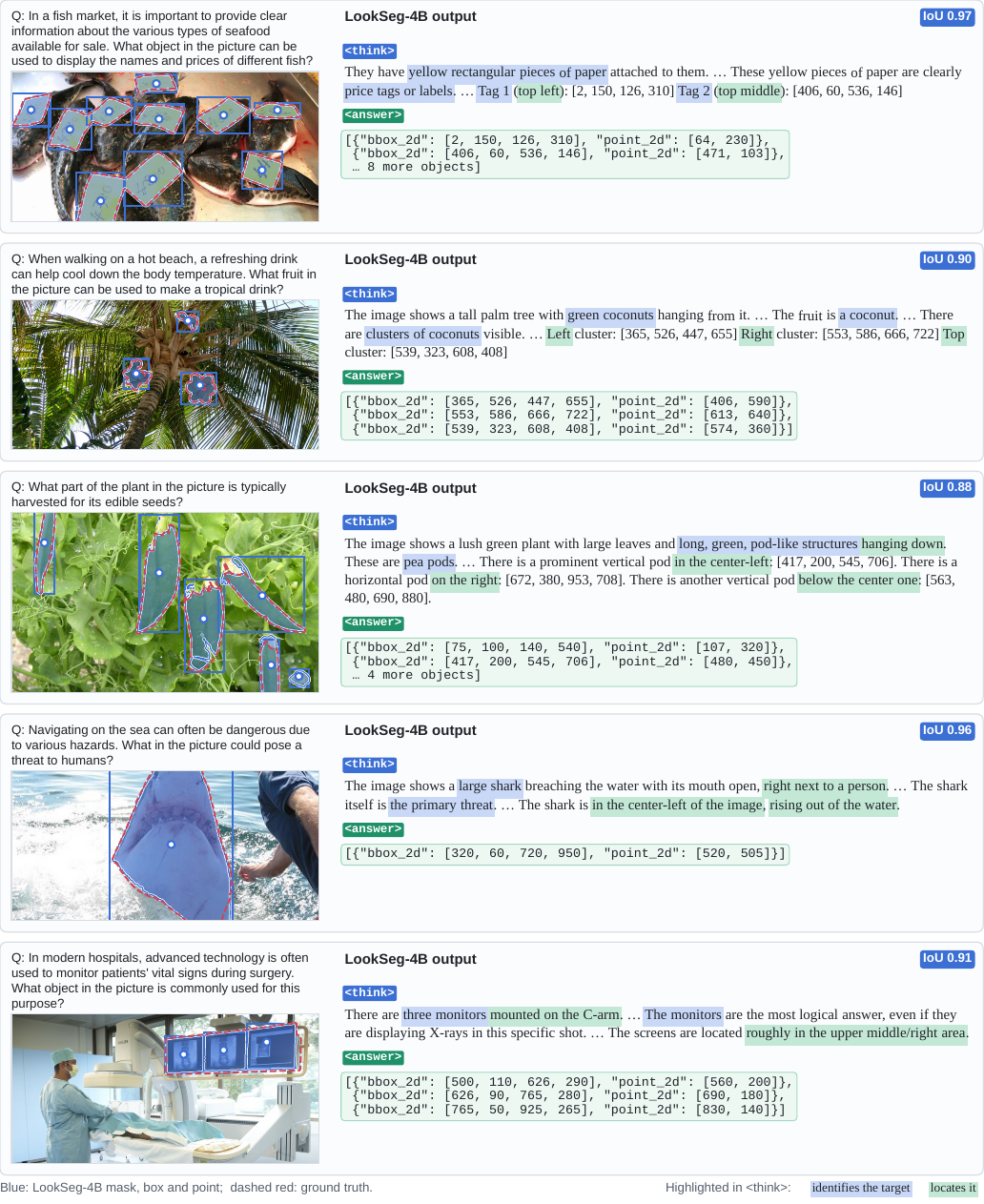}
\caption{\textbf{Additional results of \method-4B on ReasonSeg test (2/2): many instances and scene intent}, in the format of \cref{fig:supp-qual}. For answers containing more than three objects, only the first two are shown.}
\label{fig:supp-qual2}
\end{figure*}

\Cref{fig:supp-qual,fig:supp-qual2} show further test results with the reasoning and the predicted answer.
\method handles parts and functional queries (a license plate, lemon wedges to squeeze onto fish, a snail's shell, the part of a watch that shows the time), many instances of small objects (price tags, coconuts, pea pods), and queries that require inferring the intent of a scene (a shark as the threat, monitors during surgery).

\begin{figure*}[t]
\centering
\includegraphics[width=\textwidth]{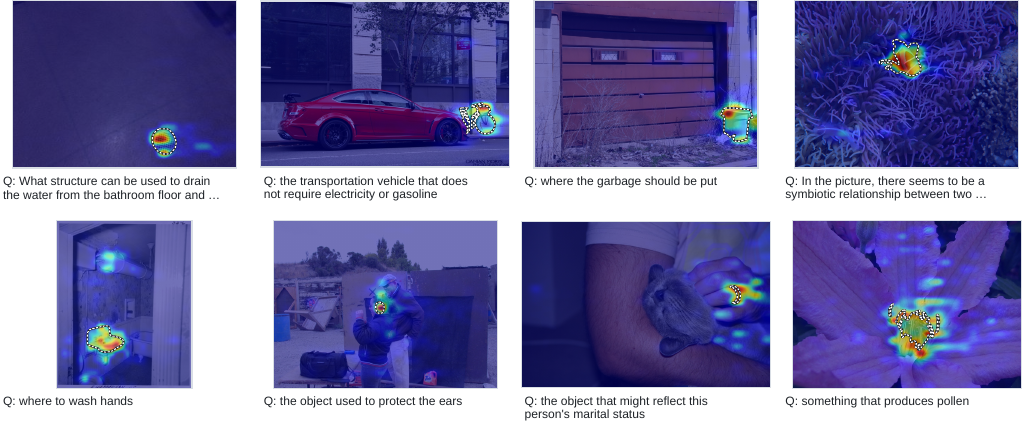}
\caption{\textbf{Routing maps of RSG} for \method-4B on ReasonSeg val (dashed: ground truth), with the query (Q) below each image. RSG is removed during standard inference.}
\label{fig:supp-router}
\end{figure*}

\section{Routing and Reasoning Analysis}
\label{supp:routing-analysis}

\paragraph{Where RSG routes.}
\label{supp:router}
\Cref{fig:supp-router} shows routing maps of \method-4B on val.
Across the 196 validation images with non-empty targets, the routing maps assign an average of 43.7\% of their mass to the ground-truth boxes.
These boxes cover an average of 24.7\% of the image area.
The fraction of mass inside the boxes exceeds their area fraction on 93\% of images, and the routing peak lies inside a box on 68\%.
For the third of images with the smallest boxes, the corresponding mass and area fractions are 19.5\% and 3.3\%.
The excess of the routing-mass fraction over the box-area fraction correlates with the per-image IoU of the student evaluated without RSG. 

\paragraph{Does the routing read the reasoning?}
\label{supp:swap}
Target concentration alone does not establish that routing depends on reasoning, because the routing map is supervised with ground-truth boxes.
We therefore conduct a controlled reasoning-swap experiment on 100 images containing two annotated objects with little box overlap (IoU $<0.1$).
We keep each image and the query for its first object fixed, but replace the complete reasoning with the student's reasoning for the second object.
The routing mass on the second object increases from 15.5\% to 20.4\%, while that on the first decreases from 51.6\% to 46.1\%.
The moderate shift is consistent with the reasoning states retaining information from the unchanged query.
The directional changes indicate that routing is sensitive to reasoning content. An open question is whether polarization cues estimated from intensity
images~\cite{lin2025rgb2pol,lin2026polarscale} can improve target
localization in scenes with strong reflections.

\paragraph{Reasoning in failures.}
\label{supp:review}
Process-level diagnostics can reveal failure modes
that aggregate performance metrics alone may
obscure~\cite{chen2025auto, zou2026fml}. We therefore examine the spatial routing and
reasoning behavior of LookSeg. We sample 40 test images on which \dvopd fails (IoU $<0.5$) and 40 on which \method fails.
We hide the model identity and ask an MLLM judge whether each response's reasoning names the ground-truth target.
The reasoning names it in 39 of the 40 failures of each model, so most failures of both models lie in localization rather than in recognizing the target.
The judge checks whether the reasoning names the target, not whether it singles out the specific instance or relation, and the samples cover failures only; the counts therefore indicate where failures arise rather than estimate the accuracy of the reasoning.

\section{Additional Results}
\label{supp:results}

\begin{table}[t]
\centering
\caption{\textbf{Answer weight} $w_{\mathrm{ans}}$ in \cref{eq:opd} for \dvopd on ReasonSeg val (Qwen2.5-VL-3B student, Dr.Seg-7B teacher, without RSG). The thinking weight is fixed at $w_{\mathrm{think}}=1$. Bold indicates the best result in each column; the shaded row marks our selected weight.}
\label{tab:supp-wans}
\small
\setlength{\tabcolsep}{4pt}
\begin{tabular}{lcc}
\toprule
$w_{\mathrm{ans}}$ & gIoU & cIoU \\
\midrule
0 & 64.65 & 56.30 \\
1 & 65.37 & 57.88 \\
2 & 63.54 & 58.92 \\
3 & 64.44 & 58.22 \\
\rowcolor{oursrow}
4 (ours) & \textbf{66.20} & \textbf{61.50} \\
5 & 66.01 & 59.18 \\
\bottomrule
\end{tabular}
\end{table}

\paragraph{Answer weight.}
\label{supp:wans}
\Cref{tab:supp-wans} varies the answer weight in \dvopd with a Qwen2.5-VL-3B student and a Dr.Seg-7B teacher.
RSG is disabled, and the thinking weight is fixed at 1.
Setting $w_{\mathrm{ans}}=0$ removes direct distillation supervision from the answer tokens.
Our choice of $w_{\mathrm{ans}}=4$ achieves the best results on both metrics, with 66.20 gIoU and 61.50 cIoU.
Compared with equal weighting ($w_{\mathrm{ans}}=1$), this setting improves gIoU and cIoU by 0.83 and 3.62 points, respectively.
Further increasing the weight to 5 reduces both metrics, supporting our choice of $w_{\mathrm{ans}}=4$ among the evaluated settings.

\begin{table}[t]
\centering
\caption{\textbf{RSG design} on ReasonSeg (Qwen3.5-4B student). The RSG variants augment \dvopd during training; RSG is removed at test time. \emph{Spatial loss only} keeps only the spatial supervision of the routing map, without the grounding memory and answer fusion; \emph{prompt query} routes with the hidden state of the last prompt token instead of the mean of the thinking states; the $\lambda$ rows drop one auxiliary loss and are otherwise identical to \method.}
\label{tab:supp-rsg-design}
\small
\setlength{\tabcolsep}{4pt}
\begin{tabular}{lcccc}
\toprule
\multirow{2}{*}{Model} & \multicolumn{2}{c}{Val} & \multicolumn{2}{c}{Test} \\
\cmidrule(lr){2-3}\cmidrule(lr){4-5}
 & gIoU & cIoU & gIoU & cIoU \\
\midrule
\dvopd & 69.4 & 63.1 & 67.8 & 60.5 \\
+ spatial loss only & 74.5 & 65.7 & 69.4 & 65.7 \\
+ RSG, prompt query & 73.9 & 62.4 & 69.1 & 64.7 \\
+ RSG, $\lambda_{\mathrm{sp}}=0$ & 74.2 & 71.4 & 68.3 & 63.2 \\
+ RSG, $\lambda_{\mathrm{proto}}=0$ & 74.0 & 68.6 & 69.8 & 64.3 \\
\rowcolor{oursrow}
+ RSG (\method) & \textbf{75.3} & \textbf{71.6} & \textbf{70.7} & \textbf{65.9} \\
\bottomrule
\end{tabular}
\end{table}

\paragraph{RSG design.}
\Cref{tab:supp-rsg-design} examines the components of RSG on the ReasonSeg validation and test splits.
Spatial supervision alone accounts for most of the gain over \dvopd: 5.1 of the full 5.9 gIoU on val and 1.6 of the full 2.9 on test.
The grounding memory and answer fusion add 0.8 gIoU and 5.9 cIoU on val, but only 1.3 gIoU and 0.2 cIoU on test, so their benefit is clearer on val than on test.
Routing with the mean thinking state instead of the last prompt token improves gIoU by 1.4 points on val and 1.6 on test, indicating that the reasoning representation matters for spatial routing.
Removing the spatial loss lowers gIoU from 75.3 to 74.2 on val and from 70.7 to 68.3 on test, and removing the prototype loss lowers it to 74.0 and 69.8.
The full design achieves the best gIoU and cIoU on both splits.

\begin{table}[t]
\centering
\caption{\textbf{Keeping RSG at inference} (\method-4B, ReasonSeg val): the answer is decoded with the grounding memory injected at scale $\alpha$. KL: per-token divergence of the answer distribution from $\alpha=0$ under the same prefix; Same: answers identical to those at $\alpha=0$.}
\label{tab:supp-inject}
\small
\setlength{\tabcolsep}{4pt}
\begin{tabular}{lcccc}
\toprule
 & gIoU & cIoU & KL & Same \\
\midrule
RSG removed (deployed) & 75.3 & 71.6 & -- & -- \\
$\alpha=0$ & 75.2 & 71.6 & 0 & 100\% \\
$\alpha=0.1$ & 75.2 & 71.6 & $1.0\times10^{-5}$ & 97.4\% \\
$\alpha=0.2$ (training) & 75.2 & 71.6 & $1.8\times10^{-5}$ & 97.4\% \\
$\alpha=0.4$ & 75.3 & 71.6 & $3.7\times10^{-5}$ & 96.9\% \\
\bottomrule
\end{tabular}
\end{table}

\paragraph{Keeping RSG at inference.}
\label{supp:inject}
RSG is normally removed before evaluation.
\Cref{tab:supp-inject} evaluates the effect of retaining it at inference.
At the training value $\alpha=0.2$, memory injection produces a per-token KL divergence of $1.8\times10^{-5}$ under the same prefix.
This agrees with the second-order estimate $\tfrac12\operatorname{Var}[\Delta_t]=1.7\times10^{-5}$ in \cref{supp:deriv}.
The greedy token changes at 0.02\% of answer positions.
Under free decoding, 97\% of the answers remain identical, and gIoU and cIoU change by at most 0.1 points.
Removing RSG therefore leaves performance essentially unchanged in this evaluation, supporting the use of the trained student without the bridge.
The deployed row and $\alpha=0$ differ only in the decoding implementation.

\begin{table}[t]
\centering
\caption{\textbf{Same student and training data} on ReasonSeg: GRPO-4B, \dvopd, and \method share the Qwen3.5-4B initialization and the training data.}
\label{tab:supp-samedata}
\small
\setlength{\tabcolsep}{4pt}
\begin{tabular}{lcccc}
\toprule
\multirow{2}{*}{Model} & \multicolumn{2}{c}{Val} & \multicolumn{2}{c}{Test} \\
\cmidrule(lr){2-3}\cmidrule(lr){4-5}
 & gIoU & cIoU & gIoU & cIoU \\
\midrule
Qwen3.5-4B (base) & 31.4 & 38.3 & 30.3 & 39.4 \\
GRPO-4B & 66.2 & 55.5 & 65.8 & 55.8 \\
\dvopd-4B & 69.4 & 63.1 & 67.8 & 60.5 \\
\rowcolor{oursrow}
\method-4B & \textbf{75.3} & \textbf{71.6} & \textbf{70.7} & \textbf{65.9} \\
\bottomrule
\end{tabular}
\end{table}

\paragraph{Same student and training data.}
The base model of \cref{tab:ablation} has not been trained on the task, so its gap to \method reflects the effect of the entire training procedure.
\Cref{tab:supp-samedata} adds GRPO-4B, which trains the same student on the same data with RL on the final answer.
On val, \dvopd improves over GRPO-4B by 3.2 gIoU and 7.6 cIoU, and RSG adds a further 5.9 and 8.5.

\begin{table}[t]
\centering
\caption{\textbf{Oracle analysis} on ReasonSeg val.
The predicted box, point, or both are replaced by the ground truth before SAM2.}
\label{tab:supp-oracle}
\small
\setlength{\tabcolsep}{4pt}
\begin{tabular}{cccccc}
\toprule
Box & Point & gIoU & cIoU & $\Delta$gIoU & $\Delta$cIoU \\
\midrule
\multicolumn{6}{l}{\textit{Seg-Zero-3B}} \\
Pred. & Pred. & 58.2 & 53.1 & -- & -- \\
Pred. & GT & 63.0 & 59.5 & +4.8 & +6.4 \\
GT & Pred. & 74.6 & 63.5 & +16.4 & +10.4 \\
GT & GT & 83.8 & 81.1 & +25.6 & +28.0 \\
\midrule
\multicolumn{6}{l}{\textit{GRPO-4B}} \\
Pred. & Pred. & 66.2 & 55.5 & -- & -- \\
Pred. & GT & 67.5 & 59.4 & +1.3 & +3.9 \\
GT & Pred. & 78.3 & 71.5 & +12.1 & +16.0 \\
GT & GT & 83.8 & 81.1 & +17.6 & +25.6 \\
\midrule
\multicolumn{6}{l}{\textit{\dvopd (4B)}} \\
Pred. & Pred. & 69.4 & 63.1 & -- & -- \\
Pred. & GT & 72.0 & 61.4 & +2.6 & $-$1.7 \\
GT & Pred. & 81.0 & 73.9 & +11.6 & +10.8 \\
GT & GT & 83.8 & 81.1 & +14.4 & +18.0 \\
\midrule
\multicolumn{6}{l}{\textit{\method-4B}} \\
\rowcolor{oursrow}
Pred. & Pred. & 75.3 & 71.6 & -- & -- \\
\rowcolor{oursrow}
Pred. & GT & 77.1 & 72.7 & +1.8 & +1.1 \\
\rowcolor{oursrow}
GT & Pred. & 82.1 & 78.4 & +6.8 & +6.8 \\
\rowcolor{oursrow}
GT & GT & 83.8 & 81.1 & +8.5 & +9.5 \\
\bottomrule
\end{tabular}
\end{table}

\paragraph{Oracle analysis.}
\Cref{tab:supp-oracle} extends \cref{tab:oracle} to \dvopd and \method.
Replacing the box helps every model far more than replacing the point, and the gain from the ground-truth box shrinks from 12.1 gIoU for GRPO-4B and 11.6 for \dvopd to 6.8 for \method.

\begin{table}[t]
\centering
\caption{\textbf{ReasonSeg test by query type} (gIoU / cIoU).
Seg-Zero-7B and \method-4B are evaluated on the same test images.}
\label{tab:supp-breakdown}
\small
\setlength{\tabcolsep}{4pt}
\begin{tabular}{lrcc}
\toprule
Subset & $n$ & Seg-Zero-7B & \method-4B \\
\midrule
All & 777 & 58.6 / 54.9 & 70.7 / 65.9 \\
Short query & 189 & 60.1 / 50.1 & 71.1 / 58.9 \\
Long query & 588 & 58.1 / 56.0 & 70.6 / 67.6 \\
\bottomrule
\end{tabular}
\end{table}

\paragraph{Query type.}
\Cref{tab:supp-breakdown} splits ReasonSeg test into short phrases and long sentences.
\method-4B performs similarly on both (71.1 and 70.6 gIoU) and improves over Seg-Zero-7B by a similar margin on each (11.0 and 12.5 gIoU).

\begin{table}[t]
\centering
\caption{\textbf{Teacher and student} on ReasonSeg. The teacher is Qwen3.5-35B after GRPO; its crop requires the ground truth, so full image + crop is not a test-time setting.}
\label{tab:supp-teacher}
\small
\setlength{\tabcolsep}{3pt}
\begin{tabular}{lcccc}
\toprule
\multirow{2}{*}{Model and input} & \multicolumn{2}{c}{Validation} & \multicolumn{2}{c}{Test} \\
\cmidrule(lr){2-3}\cmidrule(lr){4-5}
 & gIoU & cIoU & gIoU & cIoU \\
\midrule
Teacher, full image & 71.6 & 63.9 & 69.1 & 64.0 \\
Teacher, full image + crop & 73.7 & 66.8 & 72.8 & 67.2 \\
\rowcolor{oursrow}
\method-4B & 75.3 & 71.6 & 70.7 & 65.9 \\
\bottomrule
\end{tabular}
\end{table}

\paragraph{Teacher and student.}
\Cref{tab:supp-teacher} evaluates the 35B teacher of the 4B student.
Given the full image, the input available at test time, the 4B student exceeds its teacher on both splits, by 3.7 gIoU on val and 1.6 on test.
Adding the crop raises the teacher's gIoU by 2.1 points on val and 3.7 points on test.
The crop provides additional target information that is transferred through distillation to a student that never observes it.
Only the teacher with the crop, which requires the ground truth, remains above the student, by 2.1 gIoU on test; on val the student exceeds it as well (75.3 vs.\ 73.7).


\begin{figure*}[t]
\centering
\small
\begin{minipage}[t]{0.485\textwidth}
\vspace{0pt}
\begin{promptbox}{promptstu}{Student prompt}
\rmfamily
[image]\\[2pt]
Locate all objects matching this request: \pph{\{query\}}.\\
Output the thinking process in \ptag{<think>} and \ptag{</think>}.\\
Output the bbox and point in \ptag{<answer>} and \ptag{</answer>}.\\
Output one bounding box and one positive point per object in JSON format.\\
Each item must contain ``bbox\_2d'': [x1,y1,x2,y2]
and ``point\_2d'': [px,py].\\
Use full-image coordinates normalized to 0--1000. \dots''
\end{promptbox}
\end{minipage}\hfill
\begin{minipage}[t]{0.485\textwidth}
\vspace{0pt}
\begin{promptbox}{promptteach}{Teacher prompt}
\rmfamily
[full image] [target crop]\\[2pt]
Locate all objects matching this request: \pph{\{query\}}.\\
Image 1 is the full image and defines the coordinate frame.
Image 2 is a target crop for inspecting fine-grained details.\\
Output the thinking process in \ptag{<think>} and \ptag{</think>}.\\
Output the bbox and point in \ptag{<answer>} and \ptag{</answer>}.\\
Output one bounding box and one positive point per object in JSON format.\\ 
Each item must contain ``bbox\_2d'': [x1,y1,x2,y2]
and ``point\_2d'': [px,py].\\
Return one box and one positive point per object.
Use Image 1 coordinates normalized to 0--1000.\dots''
\end{promptbox}
\end{minipage}
\caption{\textbf{Prompts of the student and the teacher.} Red: filled in per sample; blue: output tags.}
\label{fig:supp-prompts}
\end{figure*}

\section{Method Details}
\label{supp:method}

\paragraph{Reasoning state.}
The reasoning state $r$ of \cref{eq:spatial_routing} is the mean of the student's final-layer hidden states over the tokens of the thinking span.
If a response contains no thinking span, $r$ falls back to the last hidden state of the response, and the teacher's reasoning state $r_T$ below is formed the same way.
If a response contains no answer span, the memory is fused into its last position only.
When the reasoning reaches its budget of 2{,}048 tokens, the transition tags that close the reasoning and open the answer are inserted; they remain in the context with zero weight in \cref{eq:opd}.

\paragraph{Coverage target.}
The coverage target of the spatial loss (\cref{eq:spatial_loss}) is computed from the union $\Omega_{\mathcal B}$ of the individual target boxes, rasterized at the original image resolution; the enclosing box of all targets is never used.
With $\Omega_i$ the region of the image covered by the merged visual token $v_i$ and $|\cdot|$ the area,
\begin{equation}
    c_i=\frac{|\Omega_i\cap\Omega_{\mathcal B}|}{|\Omega_i|},
    \qquad
    G_i=\frac{c_i}{\sum_{j=1}^{N}c_j}.
\label{eq:target_coverage}
\end{equation}
If the targets cover at least 95\% of the cells ($\sum_ic_i\ge0.95N$), $G$ is close to uniform and carries no spatial information, so the spatial loss is skipped for that sample.
Only boxes are used, also for training samples that provide masks.

\paragraph{Grounding memory.}
We incorporate explicit geometric information
alongside visual features, a strategy also explored
in image completion~\cite{lin2026geocomplete}. The geometry vector $s_i\in\mathbb R^8$ of \cref{eq:grounding_memory} contains the boundary coordinates $(x_0,y_0,x_1,y_1)$, the center $(\frac{x_0+x_1}{2},\frac{y_0+y_1}{2})$, the width, and the height of the cell $\Omega_i$, all divided by the image width or height.
The MLP has two layers ($8\to256\to d$, SiLU), and $W_v$ and $W_o$ are $d\times d$ matrices without bias, where $d$ is the hidden size of the student.

\suppneedspace{9\baselineskip}
\paragraph{Answer gate.}
The gate of \cref{eq:answer_fusion} is computed for each hidden dimension as
\begin{equation}
    g_t=g_{\min}+(1-g_{\min})\,\sigma\!\left(W_hh_t+W_gm+b\right),
\label{eq:memory_gate}
\end{equation}
where $\sigma$ is the sigmoid function and $g_{\min}=0.05$ is the lower bound of the gate.
$W_h$ and $W_g$ are initialized to zero and $b$ to $-2$, so every dimension of the gate starts at $0.05+0.95\,\sigma(-2)\approx0.16$: the memory reaches the answer from the first step, but only weakly.

\paragraph{Teacher crop prototype.}
For \cref{eq:prototype_loss}, the teacher runs a forward pass on the same response $y$ with its own input $x_T$.
Let $r_T$ be its reasoning state, formed as $r$ above, and $c_1,\dots,c_{N_c}$ its final-layer states at the image tokens of the crop.
With $\hat{\cdot}$ denoting $\ell_2$ normalization,
\begin{equation}
    z_{\mathrm{crop}}=\sum_{j=1}^{N_c}\omega_jc_j,
    \qquad
    \omega_j=\frac{\exp(\hat r_T^\top\hat c_j/\tau)}{\sum_{l=1}^{N_c}\exp(\hat r_T^\top\hat c_l/\tau)},
\label{eq:crop_pooling}
\end{equation}
with the temperature $\tau$ of the router.
This pooling has no parameters.
$P_S$ and $P_T$ map to 256 dimensions; $P_T$ is initialized as an orthogonal matrix and kept fixed, which prevents the two projections from collapsing to a constant, and both prototypes are $\ell_2$-normalized before the cosine.
RSG adds 28.9M parameters to the student, all of which are removed after training.

\section{Implementation Details}
\label{supp:impl}

\begin{algorithm}[b]
\caption{One training step of \method}
\label{alg:train}
\begin{algorithmic}[1]
\Require student $\pi_\theta$ with RSG, frozen teacher $\pi_T$, sample $(I,q,\mathcal B)$
\State $x_S\gets(I,q)$, \ $x_T\gets(I,C(I,\mathcal B),q)$
\State Sample a response $y\sim\pi_{\theta_{\mathrm{old}}}(\cdot\mid x_S)$
\State Run the student on $(x_S,y)$ and the teacher on $(x_T,y)$ to get $p_t$ and $q_t$ (\cref{eq:prefix})
\State $r\gets$ mean student state over the thinking span; $v_i\gets$ image-token states
\State $A\gets$ routing distribution of $r$ over $\{v_i\}$ (\cref{eq:spatial_routing})
\State $\lsp\gets\KL(G\|A)$ (\cref{eq:spatial_loss,eq:target_coverage})
\State $m\gets$ grounding memory from $A$, $\{v_i\}$, and $\{s_i\}$ (\cref{eq:grounding_memory})
\State $\lproto\gets1-\cos(P_Sm,\sg(P_Tz_{\mathrm{crop}}))$ (\cref{eq:prototype_loss,eq:crop_pooling})
\State $\bar p_t\gets$ answer distribution with $m$ fused (\cref{eq:answer_fusion})
\State $\lopd\gets$ weighted JSD of $\bar p_t$ (answer) and $p_t$ (thinking) against $q_t$ (\cref{eq:opd})
\State Update $\theta$ and RSG with $\lopd+\lsp+\lproto$ (\cref{eq:total_loss})
\Ensure $\pi_\theta$; the teacher and RSG are discarded
\end{algorithmic}
\end{algorithm}

\paragraph{Training.}
\Cref{alg:train} summarizes one training step.
The three losses are weighted equally ($\lambda_{\mathrm{sp}}=\lambda_{\mathrm{proto}}=1$ in \cref{eq:total_loss}); the other settings are those of \cref{sec:setup}.

\paragraph{Prompts.}
\Cref{fig:supp-prompts} presents the student and teacher prompts.
Neither prompt specifies the crop's position or includes annotation-derived coordinates.
The instruction asks for a short summary, but both models reason at length: the median reasoning length of \method-4B on the test set is 1{,}157 tokens.

\paragraph{Teachers.}
The Qwen3.5-35B teacher is trained with GRPO using the Seg-Zero codebase on our training data (RefCOCOg and VisionReasoner).
ReasonSeg is not used for training.
Dr.Seg-7B and Seg-Zero-7B in \cref{tab:general} are used as released.

\section{Derivations}
\label{supp:deriv}
\begingroup
\setlength{\abovedisplayskip}{8pt plus 2pt minus 2pt}
\setlength{\belowdisplayskip}{8pt plus 2pt minus 2pt}

We derive the gradients of the training objectives with respect to the quantities they act on.
All results below were checked against automatic differentiation in double precision; the maximum absolute deviation was below $10^{-15}$.

\suppneedspace{13\baselineskip}
\subsection{Gradient of the token-level JSD}
Let $\ell\in\mathbb R^{V}$ be the student logits at one position, $Q=\softmax(\ell)$ the student distribution $p_t$, $P$ the teacher distribution $q_t$, and $M=\beta P+(1-\beta)Q$.
For $\JSD_\beta(P\|Q)=\beta\KL(P\|M)+(1-\beta)\KL(Q\|M)$, where $\beta=\frac12$ gives the divergence of \cref{eq:opd}, differentiating with respect to $Q_k$ gives
\begin{align}
\frac{\partial\JSD_\beta}{\partial Q_k}
&=(1-\beta)\Big[\log\frac{Q_k}{M_k}+1-\frac{\beta P_k+(1-\beta)Q_k}{M_k}\Big]\nonumber\\
&=(1-\beta)\,\rho_k,
\end{align}
with $\rho=\log(Q\oslash M)$.
Through the softmax Jacobian $\operatorname{diag}(Q)-QQ^\top$,
\begin{equation}
\frac{\partial\JSD_\beta}{\partial\ell}
=(1-\beta)\,Q\odot\big(\rho-\langle Q,\rho\rangle\mathbf 1\big).
\label{eq:supp-jsd}
\end{equation}
Gradient descent lowers logits whose log-ratio $\rho_k$ exceeds its student-weighted mean $\langle Q,\rho\rangle$ and raises those below it.
It is bounded: $Q_k/M_k\le1/(1-\beta)$ gives $\rho_k\le\log\frac{1}{1-\beta}$; $M_k\le1$ gives $Q_k\rho_k\ge Q_k\log Q_k\ge-1/e$; and $\langle Q,\rho\rangle=\KL(Q\|M)\in[0,\log\frac1{1-\beta}]$.
Hence every entry of \cref{eq:supp-jsd} is bounded in absolute value by $(1-\beta)\big(\max\{e^{-1},\log\frac1{1-\beta}\}+\log\frac1{1-\beta}\big)$, which equals $\log 2\approx0.69$ for $\beta=\frac12$.
For comparison, the reverse KL $\KL(Q\|P)$ has gradient $Q\odot\big(\log(Q\oslash P)-\KL(Q\|P)\mathbf 1\big)$, which diverges where the teacher assigns vanishing probability to a token the student still considers.
This case is common in our setting: having seen the crop, the teacher concentrates its answer distribution on a few coordinate tokens.

\suppneedspace{13\baselineskip}
\subsection{Gradient of the spatial loss}
Write $\tilde z=W_q\LN(r)$, $z_r=\tilde z/\|\tilde z\|$, $\tilde k_i=W_k\LN(v_i)$, $k_i=\tilde k_i/\|\tilde k_i\|$, and $o_i=z_r^\top k_i/\tau$, so that $a_i=\softmax(o)_i$ in \cref{eq:spatial_routing}.
Since $\lsp=\KL(G\|A)=-\sum_iG_i\log a_i+\text{const}$,
\begin{align}
\frac{\partial\lsp}{\partial o_i}&=a_i-G_i,\\
\frac{\partial\lsp}{\partial\tilde z}&=\frac{1}{\tau\|\tilde z\|}\big(\mathbf I-z_rz_r^\top\big)\big(\bar k_A-\bar k_G\big),\\
\frac{\partial\lsp}{\partial\tilde k_i}&=\frac{a_i-G_i}{\tau\|\tilde k_i\|}\big(\mathbf I-k_ik_i^\top\big)z_r,
\end{align}
where $\bar k_A=\sum_ia_ik_i$ and $\bar k_G=\sum_iG_ik_i$ are the mean key directions under the routing map and under the target.
A descent step turns the query toward the keys of the covered cells and away from the keys it currently attends to; it turns the key of each under-attended covered cell ($G_i>a_i$) toward the query and the key of each over-attended cell away from it; and it vanishes when $A=G$.
The query gradient reaches the reasoning state as $J_{\LN}(r)^\top W_q^\top\,\partial\lsp/\partial\tilde z$, where $J_{\LN}$ is the Jacobian of layer normalization, and because $r$ is a mean over the thinking span $\mathcal T$, each state $h_j$, $j\in\mathcal T$, receives $1/|\mathcal T|$ of it.
Likewise, each image-token state $v_i$ receives $J_{\LN}(v_i)^\top W_k^\top\,\partial\lsp/\partial\tilde k_i$.
Both continue into the backbone, so $\lsp$ writes the target region into representations that remain after RSG is removed.

\suppneedspace{13\baselineskip}
\subsection{How distillation trains the router}
Let $\mu=\sum_ia_iW_vv_i+\operatorname{MLP}(\bar s)$ with $\bar s=\sum_ia_is_i$ be the memory before layer normalization (\cref{eq:grounding_memory}), and $\gamma=\partial\lopd/\partial\mu$.
Then
\begin{align}
\frac{\partial\lopd}{\partial a_i}&=\gamma^\top\big(W_vv_i+J_{\mathrm{MLP}}(\bar s)\,s_i\big),\\
\frac{\partial\lopd}{\partial o_i}&=a_i\Big(\frac{\partial\lopd}{\partial a_i}-\sum_{i'}a_{i'}\frac{\partial\lopd}{\partial a_{i'}}\Big).
\end{align}
Distillation therefore raises the routing weight of an image token whose readout points further along the descent direction $-\gamma$ than the routed average, including, through $J_{\mathrm{MLP}}(\bar s)\,s_i$, its position in the image.
The router thus receives two signals: $\lsp$ says where the target is, and $\lopd$ says which tokens carry evidence that moves the answer toward the teacher's.
The same path carries $\lproto$, whose gradient reaches $m$ through $P_S$ and then the router and image states through \cref{eq:grounding_memory}.

\suppneedspace{13\baselineskip}
\subsection{Gap between the fused and the deployed readout}
At an answer position, the fused and ordinary logits differ by $\Delta_t=\alpha\,W_{\mathrm{LM}}(g_t\odot W_om)$, where $W_{\mathrm{LM}}$ is the output head.
Expanding the log-partition function around the ordinary logits gives
\begin{equation}
\KL\big(\bar p_t\,\|\,p_t\big)=\tfrac12\operatorname{Var}_{k\sim p_t}\big[\Delta_{t,k}\big]+O\big(\|\Delta_t\|^3\big),
\end{equation}
so the gap between the distribution trained by $\lopd$ and the one deployed is quadratic in $\alpha$.
Rollouts are always generated through the ordinary head, so the states visited during training are those of the deployed policy.
Because a well-formed response closes its reasoning before the answer opens, $\bar p_t$ depends only on $(x_S,y_{<t})$ and is itself a valid autoregressive distribution; RSG could therefore also be kept at inference, which \cref{supp:inject} evaluates.
\endgroup


\end{document}